\pdfoutput=1
\documentclass{article} %
\usepackage[T1]{fontenc}\usepackage{lmodern}\usepackage{iclr2025_conference,times} %

\usepackage{amsmath,amsfonts,bm}

\def\eqref#1{equation~\ref{#1}}

\def\1{\bm{1}}

\DeclareMathAlphabet{\mathsfit}{\encodingdefault}{\sfdefault}{m}{sl}
\SetMathAlphabet{\mathsfit}{bold}{\encodingdefault}{\sfdefault}{bx}{n}

\usepackage{xr-hyper} %
\usepackage{hyperref}
\usepackage{url}
\usepackage{booktabs}
\usepackage{graphicx}
\usepackage{xcolor}
\usepackage{multirow}
\usepackage{longtable}
\usepackage{amssymb}
\usepackage{amsthm}
\usepackage{array}
\usepackage{microtype}
\usepackage{tikz}\usetikzlibrary{arrows.meta} %

\newtheorem{theorem}{Theorem}
\newtheorem{proposition}[theorem]{Proposition}
\newtheorem{corollary}[theorem]{Corollary}
\theoremstyle{definition}
\newtheorem{definition}{Definition}
\newtheorem{assumption}{Modelling assumption}
\theoremstyle{remark}

\newcommand{\Gfar}{G_{\mathrm{far}}}

\title{What Exact Recall Costs, and What It Misses}

\iclrfinalcopy
\author{Jinhua Wang, Leo Brunswic, Biswa Sengupta\\
LLM Suite, JP Morgan Chase \& Co\\
\texttt{jinhua.wang@jpmorgan.com}, \texttt{leo.brunswic@jpmorgan.com},\\
\texttt{biswa.sengupta@jpmorgan.com}}

\makeatletter
\newcommand{\disclaimerfootnote}[1]{\begingroup\renewcommand\thefootnote{}%
  \long\def\@makefntext##1{\noindent##1}\footnotetext{#1}\endgroup}
\makeatother

\begin{document}

\maketitle
\lhead{Preprint. December 2026}
\disclaimerfootnote{\scriptsize\textbf{Disclaimer:} This paper was prepared for informational purposes by the LLM Suite group of JP Morgan Chase and its affiliates (``JPMC'') and is not a product of the Research Department of JP Morgan. JP Morgan makes no representation, warranty or undertaking whatsoever and disclaims all liability for the completeness, accuracy or reliability of the information contained herein. This document is not intended as investment research or investment advice, or a recommendation, offer or solicitation for the purchase or sale of any security, financial instrument, financial product or service, or to be used in any way for evaluating the merits of participating in any transaction, and shall not constitute a solicitation under any jurisdiction or to any person, if such solicitation under such jurisdiction or to such person would be unlawful. \copyright\ 2026 JP Morgan Chase \& Co. All rights reserved.\\[2pt]
Preprint. December 2026.}

\begin{abstract}
Attention keeps a key and a value for every token; fixed-state models work at constant cost per token but recall less.
How much of attention's gain from distant context, its far-context gain, is exact recall of repeated text, and where does the rest come from?
Here we show that, in the models we measured, far context helps mainly through a few keys per head, not exact repeats.
Exact recall recovers a minority of the far-context gain in the five models where we measured it.
In Gemma-3-1B, exact recall costs constant work per token but recovers only 12\% of the gain on prose and 38\% on code.
The few far keys per head with the highest attention scores recover most of the gain in the seven models where we measured them.
In four of these, an index that returns keys in proportion to the square root of the length recovers nearly all of their share with sub-linear work over the lengths tested.
On exact key-value retrieval at 128K tokens, both kept much less of full attention's accuracy in two of three models.
We prove in Lean that, for uniformly random values, no bounded memory escapes forgetting.
\end{abstract}

\section{Introduction}
\label{sec:intro}

A Transformer decoder keeps a key and a value vector for every token it has read, so its memory grows with the context \citep{vaswani2017attention}.
Linear attention and state-space models keep a state of fixed size and work at constant cost per token \citep{gu2023mamba,dao2024ssd,yang2024gdn,kimilinear}.
They pay in recall: models with a fixed-size state copy and retrieve from their context worse than Transformers \citep{jelassi2024repeat,wen2024rnns}.
A model's state size trades off against its recall \citep{arora2024based,arora2024jrt}, so hybrid models keep some attention beside the recurrent state \citep{lieber2024jamba,ren2025samba}.

Exact recall itself does not need a key-value cache.
A model that keeps its tokens can find where the current context occurred before and read what followed it.
A pointer to that position costs about $\log_2 N$ bits for $N$ tokens, whereas the far key-value cache of Gemma-3-1B costs 32{,}768 bits per token.
Compressors~\citep{ziv1977universal,cleary1984ppm,mahoney2007lpaq1}, cache language models~\citep{kuhn1990cache,grave2017cache,merity2017pointer}, induction heads~\citep{olsson2022induction}, RWKV-8's ROSA~\citep{blinkdl2025rosa} and speculative decoders~\citep{yang2023llma,hu2024samdecoding} all exploit such earlier occurrences (Section~\ref{sec:related}).

The open question is how much of a pretrained Transformer's gain from distant context, its far-context gain, is this kind of recall, and where the rest lives.
Context beyond 2K tokens helped two long-range models only on a small set of tokens, such as tokens that can be copied from far back \citep{sun2021longrange}.
Perplexity averages away the few tokens that need long context \citep{fang2024perplexity}.
Exact suffix retrieval, added with training, restores much of a windowed model's long-context ability \citep{zheng2026rosatuning}; added to a frozen model with a trained read, it helped only on verbatim repeats \citep{thorballer2026rosaeval}.
For frozen pretrained models, we found no measurement of the share of the far-context gain that an exact memory with constant work per token recovers, nor of how that share falls when the memory is bounded.

The theory of what a bounded memory can recall is also incomplete.
Lower bounds on the state that recall needs are stated for particular tasks and model classes \citep{bhattamishra2024separations,sanford2023representational,arora2024jrt,wang2026compression,haris2025compression,chen2026streaming}, and a mutual-information scaling law of natural text bounds how fast a model's history state must grow for long-context modelling \citep{chen2025l2m}.
Conversely, when the mutual information between past and future is bounded, a model of the last few tokens predicts nearly as well, on average, as one that sees the whole past \citep{sharan2018short}.
Memory summed over lags has long been studied for linear networks \citep{jaeger2002short,white2004short,ganguli2008memory,dambre2012information}, and later bounds cover reservoirs, noisy linear memories and complex synapses \citep{gonon2020memory,ballarin2024memory,lee2026fisher,lahiri2013frontier}.
In the records we could check, we found no such bound for an arbitrary memory, with recall counted against its number of states, and none that is machine-checked.

\begin{figure}[t]
\centering
\includegraphics[width=\linewidth]{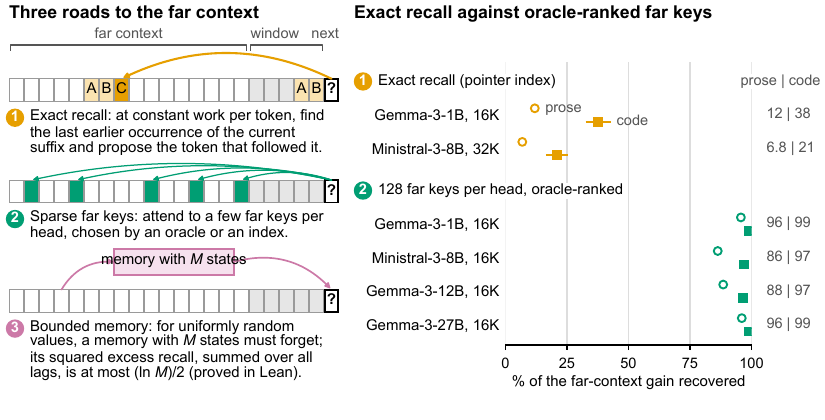}
\caption{\textbf{In the models shown, far context helps mainly through a few keys per head, not exact repeats.}\ Markers give the share on prose (circles) and code (squares), with 95\% intervals from 2{,}000 document resamples; oracle-ranked keys are those with the highest attention scores.}
\label{fig:synopsis}
\end{figure}

This paper studies recall from the document's own context; a companion paper of ours studies memories filled from the training text \citep{wang2026countrepeats}.
Here we show that, in the models we measured, far context helps mainly through a few keys per head, not exact repeats (Figure~\ref{fig:synopsis}).
Exact recall recovers a minority of the far-context gain in the five models where we measured it.
The few far keys per head with the highest attention scores recover most of the gain in the seven models where we measured them.
In four of these, an index that returns keys in proportion to the square root of the length recovers nearly all of their share with sub-linear work over the lengths tested.
On exact key-value retrieval at 128K tokens, both kept much less of full attention's accuracy in two of three models.

We also prove in Lean that, for uniformly random values, no bounded memory escapes forgetting.

\begin{figure}[t]
\centering
\includegraphics[width=\linewidth]{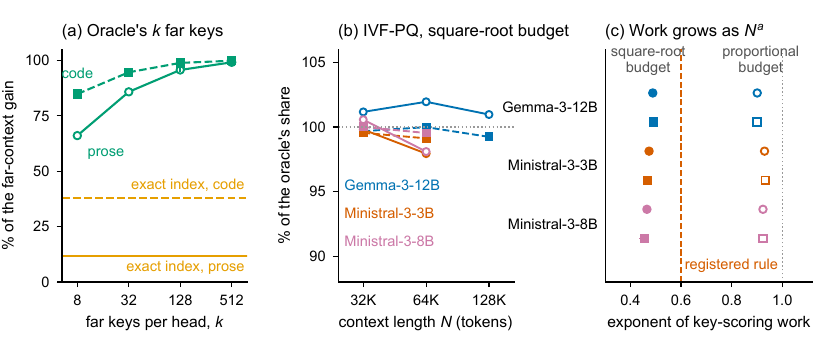}
\caption{A few far keys per head carry the far-context gain. (a) Gemma-3-1B's gain recovered by the oracle's $k$ far keys per head, against the exact index (orange). (b) IVF-PQ's share of the oracle's share at a square-root budget. (c) Fitted exponents of key-scoring work. Bars: 95\% intervals.}
\label{fig:keys}
\end{figure}

\begin{itemize}
\item \emph{Few keys carry the gain.} A few far keys per head, those with the highest attention scores, recover most of the far-context gain in the seven models where we measured them (Section~\ref{sec:sparse}, Figure~\ref{fig:keys}).
\item \emph{An index recovers their share.} With a square-root budget of far keys~\citep{child2019sparse,roy2021routing,haris2025knn}, an approximate index keeps nearly all of their share in four models, with sub-linear work over the lengths tested (Section~\ref{sec:sparse}, Figure~\ref{fig:keys}).
\item \emph{Exact recall is cheap.} An exact-recall index that verifies its reads, a bounded form of the exact suffix retrieval of compressors and of ROSA, does constant work per token, and an occupancy law predicts its share at every tested index size (Section~\ref{sec:law}, Figure~\ref{fig:price}).
\item \emph{No bounded memory escapes forgetting.} We prove in Lean~4 with Mathlib~\citep{mathlib2020} that, for uniformly random values, a memory with $M$ states has squared excess recall (recall above chance), summed over lags, of at most $(\ln M)/2$ (Section~\ref{sec:limits}, Figure~\ref{fig:forget}).
\end{itemize}
Every mathematical statement is proved in Lean or labelled as a definition, a modelling assumption or an empirical finding (Appendix~\ref{app:lean}); every registered prediction is listed with its outcome, failed ones included, and unregistered analyses are labelled exploratory (Appendix~\ref{app:prereg} and Supplement~\ref{supp:prereg}).

\section{Setting: the far-context gain and a verified pointer index}
\label{sec:setting}
\label{sec:index}

We measure how much of a model's gain from distant context a memory recovers.
A language model reads tokens $x_1, x_2, \dots$ and, at position $t$, predicts $x_{t+1}$ with loss $\ell(t) = -\ln p(x_{t+1} \mid x_{\le t})$.
We compare the model with a copy whose global attention layers see only the first token and the last $W$ positions.
The \emph{far-context gain} $\Gfar(W) = \operatorname{mean}_{t \ge W}\big[\ell_W(t) - \ell_{\mathrm{full}}(t)\big]$ is the loss per token that full attention saves over this window.
A memory that proposes a candidate token is mixed with the windowed model, with a weight fitted on calibration documents.
Its \emph{recovered share} $R$ is the fraction of $\Gfar$ that this mixture recovers; Appendix~\ref{app:theorems} gives both definitions and the registered analysis scripts that compute them.

The verified pointer index finds where the current context occurred before and proposes the token that followed it.
For each context order $o$, it hashes the key, the last $o$ tokens, into one of $B$ slots, which keeps a pointer to the latest position with that key.
To predict, it looks up each order's slot and verifies the pointer by comparing the stored context with the current one, token by token.
It then proposes the token that followed the longest verified match.
The \emph{exact index} is the same construction without collisions.

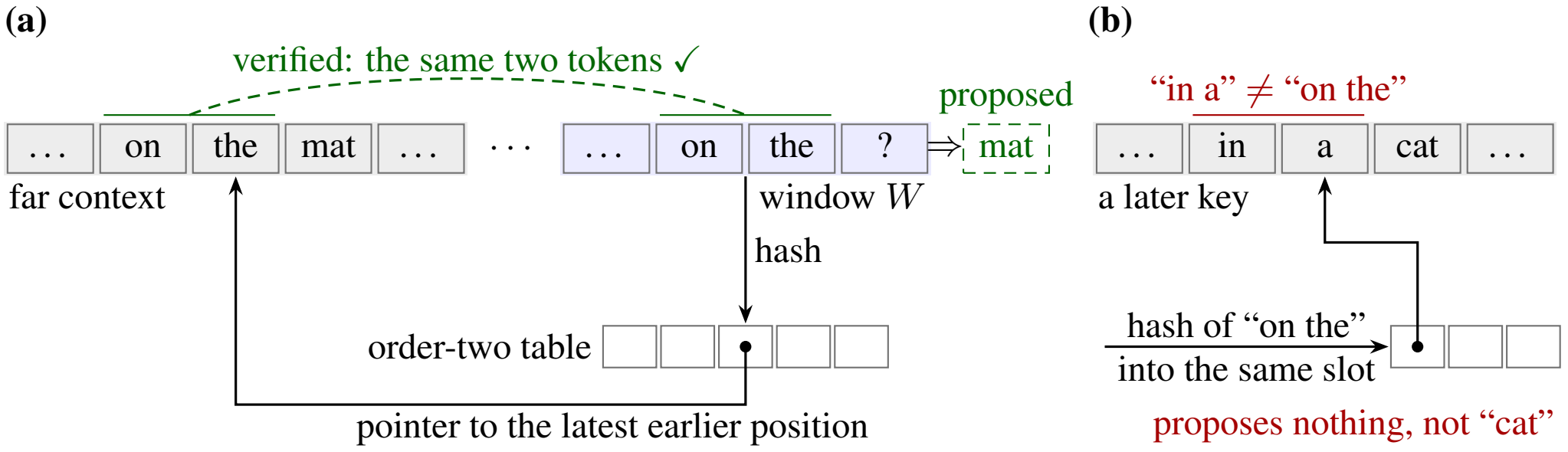
\begin{figure}[t]
\centering
\begin{tikzpicture}[x=1cm, y=1cm, font=\footnotesize,
  tok/.style={draw=black!55, minimum width=0.74cm, minimum height=0.42cm, inner sep=0pt},
  slot/.style={draw=black!55, minimum width=0.46cm, minimum height=0.36cm, inner sep=0pt},
  arr/.style={-{Stealth[length=1.6mm]}, semithick},
  ok/.style={green!40!black},
  no/.style={red!65!black}]
\node[anchor=north west, inner sep=0pt, font=\footnotesize\bfseries] at (0, 3.95) {(a)};
\fill[black!7] (0.0, 2.48) rectangle (4.0, 2.94);
\fill[blue!8] (4.8, 2.48) rectangle (8.0, 2.94);
\foreach \px/\lbl in {0.4/\dots, 1.2/on, 2.0/the, 2.8/mat, 3.6/\dots, 5.2/\dots, 6.0/on, 6.8/the, 7.6/?}
  \node[tok] at (\px, 2.71) {\strut\lbl};
\node at (4.4, 2.71) {$\cdots$};
\node[anchor=north west, inner sep=1pt] at (0.0, 2.45) {far context};
\node[anchor=north east, inner sep=1pt] at (8.0, 2.45) {window $W$};
\draw[ok] (0.86, 3.0) -- (2.34, 3.0);
\draw[ok] (5.66, 3.0) -- (7.14, 3.0);
\draw[ok, densely dashed, semithick] (1.6, 3.0) .. controls (2.6, 3.42) and (5.4, 3.42) .. (6.4, 3.0);
\node[ok, anchor=south, inner sep=1pt] at (4.0, 3.33) {verified: the same two tokens \checkmark};
\node at (8.12, 2.71) {$\Rightarrow$};
\node[tok, draw=green!40!black, densely dashed, text=green!40!black] at (8.65, 2.71) {\strut mat};
\node[ok, anchor=south, inner sep=1pt] at (8.65, 2.97) {proposed};
\foreach \px in {5.4, 5.9, 6.4, 6.9, 7.4} \node[slot] at (\px, 1.0) {};
\fill (6.4, 1.0) circle (0.05);
\node[anchor=east, inner sep=2pt] at (5.15, 1.0) {order-two table};
\draw[arr] (6.4, 2.47) -- node[right, inner sep=2pt] {hash} (6.4, 1.2);
\draw[arr] (6.4, 1.0) -- (6.4, 0.5) -| (2.0, 2.47);
\node[anchor=north west, inner sep=1pt] at (3.0, 0.47) {pointer to the latest earlier position};
\node[anchor=north west, inner sep=0pt, font=\footnotesize\bfseries] at (9.35, 3.95) {(b)};
\fill[black!7] (9.4, 2.48) rectangle (13.4, 2.94);
\foreach \px/\lbl in {9.8/\dots, 10.6/in, 11.4/a, 12.2/cat, 13.0/\dots}
  \node[tok] at (\px, 2.71) {\strut\lbl};
\node[anchor=north west, inner sep=1pt] at (9.4, 2.45) {a later key};
\draw[no] (10.26, 3.0) -- (11.74, 3.0);
\node[no, anchor=south, inner sep=1pt] at (11.0, 3.02) {``in a'' $\neq$ ``on the''};
\foreach \px in {12.2, 12.7, 13.2} \node[slot] at (\px, 1.0) {};
\fill (12.2, 1.0) circle (0.05);
\draw[arr] (12.2, 1.0) |- (11.4, 1.9) -- (11.4, 2.47);
\draw[arr] (9.5, 1.0) -- node[above, inner sep=2pt] {hash of ``on the''} node[below, inner sep=2pt] {into the same slot} (11.95, 1.0);
\node[no, anchor=north, inner sep=1pt] at (11.65, 0.5) {proposes nothing, not ``cat''};
\end{tikzpicture}
\caption{The verified pointer index never returns a wrong context; it only forgets. (a) The key ``on the'' hashes to a slot that points to its latest earlier position; the two tokens there match, so the index proposes ``mat''. (b) A later key took the slot, so the index proposes nothing.}
\label{fig:index}
\end{figure}

A small example shows how this works, with one token per word (Figure~\ref{fig:index}).
Suppose the text so far ends in ``on the'', and ``on the'' occurred much earlier, followed by ``mat''.
The table of order two then holds a pointer to that earlier position.
The index checks that the two tokens ending at that position are ``on the'' and proposes the token after them, ``mat''.
If a different key had since taken the same slot, the pointer would be gone, and the index would propose nothing rather than a wrong word.

Verification means that the index never returns a wrong context. It only forgets, when a later key takes a pointer's slot (Theorem~\ref{thm:index}).

Our main measurements use Gemma-3-1B \citep{gemmateam2025gemma3}, with its four global attention layers limited to a window of $W = 1{,}024$ tokens.
We scored 256 documents of educational web text \citep{penedo2024fineweb} and 142 of Python code, each cut to 16{,}384 tokens, and used half of each to fit the mixture.
Intervals are 95\% bootstrap intervals over test documents \citep{efron1979bootstrap}.
Appendix~\ref{app:protocol} gives the protocols of all models; Appendix~\ref{app:prereg} and Supplement~\ref{supp:prereg} give every registered prediction.

\section{Exact recall is cheap but misses most of the far-context gain}
\label{sec:exact}
\label{sec:share}
\label{sec:law}

Exact recall is cheap.
Per token, the index computes one key per order, reads and writes one slot per order, and compares at most 64 tokens per order: its work per token is constant.
In Gemma-3-1B, an index with 4{,}096 slots per order takes more than 900 times fewer bits than the far key-value cache.

A bounded index pays only by forgetting.
If the keys written after a pointer fall into independent, uniformly random slots (Assumption~\ref{ass:uniform}), the pointer survives $F$ later distinct keys with probability
\begin{equation}
\Pr[\text{a pointer survives } F \text{ later distinct keys}] = (1 - 1/B)^F .
\label{eq:survival}
\end{equation}
This count is the classical one behind hashed tables \citep{bloom1970space}. The price is thus counted in distinct keys, not in tokens, as in the reuse distance of cache models \citep{mattson1970evaluation,yuan2018locality}.
A companion paper applies this count to hashed $n$-gram tables \citep{wang2026countrepeats}.

\begin{figure}[t]
\centering
\includegraphics[width=\linewidth]{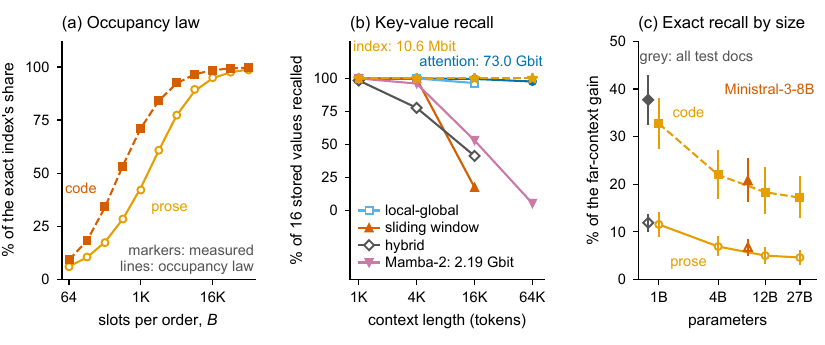}
\caption{Exact recall is cheap but misses most. (a) Gemma-3-1B: share kept with $B$ slots, measured and predicted. (b) Recall of 16 stored pairs; unmeasured cells absent. (c) The exact index's share by size: Gemma-3 on a subset of the test documents (grey: Gemma-3-1B on all) and Ministral-3-8B-Base at 32K.}
\label{fig:price}
\end{figure}

Weighting each order's gain by the chance that it is the first whose pointer survives turns Equation~\eqref{eq:survival} into an occupancy law for the share that an index keeps, as cache models predict miss probabilities under random replacement \citep{berg2004statcache,gallo2012random,martina2016unified} (Appendix~\ref{app:theorems}).
The law predicts the measured share at every size from 64 to 65{,}536 slots per order (Figure~\ref{fig:price}a).
Its error stays within 1.1\% of the exact index's share on prose and 0.5\% on code.
With 4{,}096 slots per order, the index keeps 77\% of that share on prose and 93\% on code.
The law treats each table as a set of bins that later keys fill at random: a pointer survives as long as no later key lands in its bin.
Small tables fill quickly and keep only recent contexts, while large tables keep almost everything that the exact index keeps.

On key-value recall with verbatim keys, the index recalls every queried value up to 64K tokens with 6{,}900 times fewer state bits than the cache of the full-attention model Ministral-3-8B at that length (Figure~\ref{fig:price}b; Appendix~\ref{app:kv}).
A Mamba-2 model, whose state is fixed, recalls at most 17\% of the values at 64K tokens.
The index's advantage is specific to verbatim cues, which this task guarantees and natural text often does not.

But exact recall misses most of the far-context gain.
In Gemma-3-1B, the exact index recovers 12\% of the gain on prose and 38\% on code (Figure~\ref{fig:synopsis}).
We had registered that it would carry at least 25\% and 40\%. Both predictions failed.
A control that recalls a random far token recovers almost nothing (Appendix~\ref{app:exact}).
In Ministral-3-8B-Base at 32K tokens, it recovers even less (Figure~\ref{fig:synopsis}).

Across four Gemma-3 sizes, from 1B to 27B parameters, the exact index's share of the far-context gain falls with size, and verbatim recall stays a minority of that gain at every size.
The registered verdict was partial at every size (Figure~\ref{fig:price}c; Appendix~\ref{app:exact}).
In an exploratory split, 70\% of Gemma-3-1B's gain on prose arises where the exact index proposes nothing or the wrong token, so no mixture with its proposal can recover it.

\section{A few far keys per head carry the gain, and an approximate index recovers their share}
\label{sec:sparse}

\subsection{A few far keys carry the gain}
\label{sec:farkeys}

A few far tokens carry the far-context gain.
Give each head of Gemma-3-1B, at each query, only the 128 far keys with the largest attention logits (Figure~\ref{fig:keys}a).
The model then recovers 96\% of its far-context gain on prose and 99\% on code.
The oracle ranks every far key to choose its 128, so it shows where the far-context gain lives. It is not a cheap memory.

The oracle's keys carry the gain even where the exact index has no right token, and in three larger models (Figure~\ref{fig:synopsis}).
They also carry most of it in Gemma-3-4B and in Ministral-3-3B and -14B.
By our registered rule, though, Ministral-3-3B is mixed on prose. Where the exact index has no right token, its oracle keys recover 77\% of the prose gain, below the 80\% bar (Appendix~\ref{app:search}).
It was known that a few tokens carry most of the attention weight and that a top-$k$ oracle keeps dense attention's task accuracy \citep{zhang2023h2o,gupta2021topk,gao2026nearoracle,wang2026oracleprefill}, though not on every task \citep{chen2024magicpig}; our test measures their share of the gain in loss.

\subsection{A square-root budget and an index keep their share}
\label{sec:sqrtbudget}

The cheap searches of our first registered test found these keys only in part: the best recovered 44--81\% of the oracle's share in two models at 16K tokens (Appendix~\ref{app:search}).
In Gemma-3-12B, a fixed number of far keys per head holds a falling share of the far-context gain as the context grows (Appendix~\ref{app:search}).

A budget that grows as the square root of the length keeps the oracle's share.
Such a budget grows more slowly than the context, so an index whose work follows the budget does ever less work per query than scoring every far key.
With such a budget, the oracle's share in Gemma-3-12B and -4B stayed within 2 points of its 32K level up to 128K tokens.
In Ministral-3-3B-Base and -8B-Base \citep{liu2026ministral}, it did so up to 64K tokens. Appendix~\ref{app:search} gives the budget's formula.

In a later registered test on a subset of the same documents, Ministral-3-3B's share stayed within 3 points of its 32K level up to 128K tokens.

Trained sparse attention reads about $\sqrt{N}$ keys per query \citep{child2019sparse,roy2021routing}, and $k$NN attention has been analysed with about $\sqrt{N}$ nearest keys per query \citep{haris2025knn}. A single black-box maximum-inner-product index must retrieve about that many unless the keys and queries are augmented \citep{zharkov2026blackbox}; a sampling estimator reads fewer values, but scans every key \citep{li2026perturbed}.

In four pretrained models, the number of far keys that holds 80\% of a head's attention, a top-$p$ budget \citep{lin2025twilight}, grows sub-linearly in most heads, at about the rate of the head's information dimension \citep{hentschel1983generalized}. Longer sequences are known to tolerate higher sparsity \citep{nawrot2025sparse,anson2025scaleinv}, and theory links key geometry to the keys that keep attention mass \citep{bruno2026scaling}.
But that dimension did not forecast this number better than its own trend by the margin we had registered, a test that failed in all four models (Appendix~\ref{app:search}).

An approximate nearest-neighbour index recovers nearly all of the oracle's share with sub-linear work.
With a budget of far keys per head that grows as the square root of the length, IVF-PQ \citep{jegou2011product} kept at least 94\% of the oracle's share. Its weakest cell was Ministral-3-3B's prose at 128K tokens.

IVF-PQ's key-scoring work per query in the last quarter of each document, not counting its lookup tables, grew about as $N^{0.49}$ from 32K to 128K tokens in Gemma-3-12B and -4B.
In Ministral-3-3B and -8B, it grew about as $N^{0.45}$ to $N^{0.47}$ from 32K to 64K tokens (Figure~\ref{fig:keys}c).

That growth is sub-linear by our registered rule, a work exponent of at most 0.6.
The work exponents measure key-scoring work, not time: they exclude index construction and lookup tables.

Exact reranking explains why an approximate index can keep the oracle's share.
If $\lVert q\rVert\,\lVert k - \hat k\rVert \le \varepsilon$ for every far key, an approximate score errs by at most
\begin{equation}
\lvert q\cdot k - q\cdot \hat k\rvert \le \lVert q\rVert\,\lVert k - \hat k\rVert \le \varepsilon ,
\label{eq:search}
\end{equation}
so every exact top-$k$ key scores at least the $k$-th largest approximate score minus $2\varepsilon$, and reranking the candidates within that margin returns a top-$k$ set.
Our first registered sub-linear test failed in Gemma-3-1B, whose context ends before the test's longest length (Appendix~\ref{app:search}).

We also registered a variant that kept 128 exact far keys per head and replaced the unread keys of each probed IVF cell by one summary of their mean score and value, as in multipole attention, PQ-HSA, clustered attention and OpenAttention \citep{hooper2025multipole,shao2026pqhsa,vyas2020clustered,yu2026openattention}.
In Gemma-3-4B its share fell by more than our registered tolerance as the context grew to 128K tokens, so the test was killed by its registered rule, although at that length the summaries added 18 points of the prose far-context gain (Appendix~\ref{app:prereg}).

We also registered an assembly of the window, the square-root budget, our companion paper's count tables \citep{wang2026countrepeats} and the verified pointer index, in Gemma-3-4B and Ministral-3-3B at 32K and 64K tokens.
The index added nothing once the budget was read (in all 8 cells), but the assembly still lost 0.012--0.028 nats per token to full attention on unseen text at 64K, and our registered prediction for it failed (Appendix~\ref{app:prereg}).
That the index adds nothing there is in line with earlier findings that far context helps on few tokens \citep{sun2021longrange} and that exact retrieval, as a side channel of a frozen model, helps mainly on verbatim repeats \citep{thorballer2026rosaeval}. Added with training, such retrieval restores much of a windowed model's long-context ability \citep{zheng2026rosatuning}.

We registered a test of exact-match key-value retrieval with Lost in the Middle's UUID keys \citep{liu2023lost}, with sparse attention at every position and one context of 32 questions per cell (Appendix~\ref{app:tasks}).
At 131{,}072 tokens, in Gemma-3-12B and Ministral-3-3B, two of the three models run at that length, the square-root oracle answered 21\% and 0\% as many questions correctly as full attention.
IVF-PQ answered 14\% and 6\% as many.
In the third model, full attention answered too few questions to tell.
By our registered rule the result does not transfer to this task: our loss-based share overstates what the square-root budget keeps on exact retrieval.

\subsection{The gain spreads over octaves of distance}
\label{sec:octavegain}

The far-context gain is spread over many octaves of distance, with the same shape in four models (Appendix~\ref{app:exact}).
On prose, the gain per octave fell from the first octave beyond the 1{,}024-token window to the third and then stayed level in Gemma-3-1B, Ministral-3-8B, Gemma-3-4B and Gemma-4-26B-A4B \citep{gemmateam2026gemma4}.
A single power law in the distance fitted Gemma-3-4B's prose octaves poorly but Gemma-3-1B's on new documents acceptably.

Hiding the first 1{,}024 tokens of the document removed 22\% to 46\% of the prose gain from beyond 16{,}384 tokens, depending on the model and the documents.
On Gemma-3-1B's new documents this share was 34\%, below the interval we had registered from its first 48 documents, so that prediction failed.

\section{No bounded memory escapes forgetting}
\label{sec:limits}

For uniformly random values, every memory with a bounded number of states must forget. For random bits, $1/2$ is the critical exponent of that forgetting.
The bounds constrain only memories whose state is small compared with the information they must recall; a memory that keeps the token history, like our index, is not constrained.
A memory reads $n$ values, each uniform on $V$ possibilities, stores one of $M$ states and answers each query from its state alone (Definition~\ref{def:memory}).
Its recall of query $i$ is $r_i$, and its excess recall is $r_i - 1/V$.
This definition covers recurrent and state-space models, bounded key-value caches, fast weights and hashed tables \citep{ba2016fastweights,schlag2021linear,sun2024ttt}.

Summed over queries, the information that recall carries about the values is at most $\ln M$, and storing $k$ values exactly attains this bound (Theorem~\ref{thm:frontier}).
Exact recall of a growing number of facts therefore needs a growing state. That is why a cheap exact memory keeps the history.
For bits, the recall frontier is the classical bound on random access codes \citep{ambainis1999dense,nayak1999optimal}, and for $V$-ary values it follows from Fano's inequality \citep{gerchinovitz2017fano}; we add its log-loss form for teacher-forced recall, its tightness and a Lean proof.

Each value in such a stream is a fresh random fact, so no rule can predict it, and the recall frontier caps the total information that recall carries.
Every new write competes for that fixed budget, so recall of old values must fade towards chance; the forgetting law says how fast.

\begin{theorem}[Forgetting law]
\label{thm:forgetting}
Let $V \ge 2$. For every memory with $M$ states and every read-out, with queries ordered by lag,
\begin{equation}
\sum_{\ell=1}^{n} \Big(r_\ell - \frac{1}{V}\Big)^2 \le \frac{\ln M}{2} ;
\label{eq:forgetting}
\end{equation}
the same holds for randomized memories with finitely many random outcomes, with recall averaged over the randomness.
\end{theorem}
It follows from the recall frontier and the two-point form of Pinsker's inequality \citep{canonne2022short}.

Recall that decays as $a/\sqrt{\ell}$ can last at most $M^{1/(2a^2)}$ lags, and slower decay cannot last for a number of lags exponential in the state bits.
Informally, the squares of $a/\sqrt{\ell}$ sum to about $a^2$ times the logarithm of the number of lags, so the cap of Equation~\eqref{eq:forgetting} is reached only after exponentially many lags; slower decay reaches it sooner.

The square-root rate is attainable with logarithmic state.
A memory with $2J$ bits that stores majority bits at $J$ time scales attains the square-root rate (Theorem~\ref{thm:multiscale}).
It recalls a random bit at lag $\ell$ with probability at least $\tfrac12 + 1/(2\sqrt{2\ell})$, for every $\ell \le 2^{J+1}-2$.
In this sense, $1/2$ is the critical exponent of forgetting.
Cascade models of synapses \citep{fusi2005cascade,benna2015principles} and multi-timescale recurrent networks \citep{koutnik2014clockwork,mahto2021multitimescale} also store at several time scales.

\begin{figure}[t]
\centering
\includegraphics[width=\linewidth]{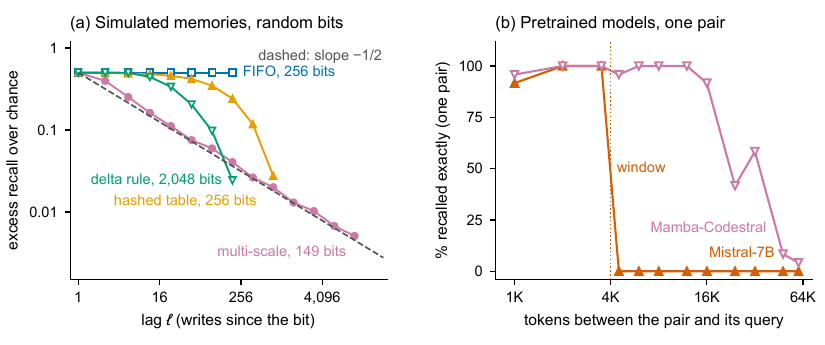}
\caption{Forgetting. (a) Simulated memories on random bits: excess recall over chance against the lag, where it exceeds three standard errors; the dashed line has slope $-1/2$. (b) Exact recall of one stored pair against its distance from the query in two pretrained models; the dotted line marks Mistral-7B's window.}
\label{fig:forget}
\end{figure}

Simulated memories obey the law (Figure~\ref{fig:forget}a).
A multi-scale majority memory with 149 bits forgets as a power law with fitted slope $-0.498$, inside our registered band (Appendix~\ref{app:value}).
Gated linear-attention and delta-rule memories with 2{,}048 bits are at chance at lags from 8{,}192 to 16{,}383, and a first-in-first-out buffer forgets in a cliff.

At the lengths we measured, the bounds do not bind for pretrained models. The values in our streams carry far fewer bits than their states hold (Appendix~\ref{app:against}).
Mistral-7B \citep{jiang2023mistral} forgets in a step at its window, and Mamba-Codestral in a cliff, from 92\% to 8\% within a factor of 3 in distance (Figure~\ref{fig:forget}b).
In the models we measured, attention re-uses a cached key with a probability that falls with the time since its last use, closer to a power law than to an exponential (Appendix~\ref{app:against}). Re-attention after gaps and eviction scores that decay with a key's age are known \citep{liu2023scissorhands,zhang2025lazyeviction,matam2026memdecay,xiang2026nohaircache}, and the form is that of ACT-R's base-level learning and of the statistics of human memory \citep{lex2019hashtag,anderson1991reflections}.

Appendix~\ref{app:facts} turns to adding facts at inference, in the weights or in a store beside the model.
A registered test of how close test-time updates in the weights come to the damped own-text K-FAC estimate of their frontier \citep{amari1998natural,martens2015optimizing} was stopped by its registered kill rule (Appendix~\ref{app:facts}).
By our registered rule, the natural-gradient step reached that estimate only in Gemma-3-270M, and second order did not describe test-time learning at the smallest forgetting budget in Gemma-3-1B and Ministral-3-3B.

\section{Related work}
\label{sec:related}

Supplement~\ref{supp:related} extends each paragraph below with further work.

\paragraph{Recall in models with a fixed state.}
Recall explains most of the gap between gated convolutions and attention \citep{arora2023zoology}, and state size trades off against recall \citep{arora2024based}.
At 8B parameters, pure Mamba models lag Transformers on tasks that need strong copying, while a hybrid with 7\% attention layers matches them \citep{waleffe2024empirical}.
In Mamba-based models the longest context at which a five-digit passkey is retrieved accurately grows exponentially with the state size \citep{chen2025stuffed}.
Our bound holds, for uniformly random values, for any memory with a bounded number of states and any read-out (Section~\ref{sec:limits}).

\paragraph{Copying memories and exact stores.}
Our index is a form of the match model of context-mixing compressors \citep{mahoney2007lpaq1}, with one table per context order and pointers verified against the history.
ROSA, inside RWKV-8, feeds the network the token that followed the longest earlier occurrence of the current suffix \citep{blinkdl2025rosa}.
Trained exact stores also appear as a parallel associative memory \citep{ahmed2026pcaf} and as hashed $n$-gram notes in hybrid models \citep{aquinomichaels2026ingram}.
These works train or tune an architecture; we measure, without training, the share of a frozen model's far-context gain that exact recall delivers, and give the law of its price.
Our companion paper finds that memories filled by counting during training lower perplexity far more on text seen in training than on new text \citep{wang2026countrepeats}.

\paragraph{How language models use distant context.}
Many inference methods attend to only a few distant keys: top-$k$ attention \citep{gupta2021topk}, query-aware pages \citep{tang2024quest} and product-quantized keys \citep{zhang2024pqcache}.
Nearest-neighbour indexes over the keys, adapted to the queries, read 1--3\% of the keys at near full-attention accuracy \citep{liu2024retrievalattention}.
We measure the share of the far-context gain that such keys carry in frozen models, and a budget for them that keeps this share as the context grows, over the lengths we tested (Section~\ref{sec:sparse}).

\paragraph{Memory capacity in statistical physics and neuroscience.}
Memory capacity is classical for Hopfield networks \citep{hopfield1982neural,amit1985storing}, and memory summed over lags for linear networks, where Fisher memory is at most $N$ for $N$ neurons \citep{ganguli2008memory}.
Networks of bounded synapses forget old memories as they store new ones \citep{nadal1986networks,parisi1986memory,amit1994learning}, which limits their storage capacity \citep{fusi2007limits}, and \citet{lahiri2013frontier} bound the memory curves of synapse models.
Embedding memories under interference forget as a power law whose exponent the authors compare with a human exponent near 0.5 \citep{raybarman2026geometry}.
Every semantic memory system with a finite local dimension must forget \citep{raybarman2026price}. Echo state networks with critical connectivity and input-anticipating learning \citep{mayer2015critical} and trained recurrent networks \citep{livi2026anticollapse} can forget as a power law.
We found no prior statement of our forgetting law, its horizon or its critical exponent in the records we could check (Appendix~\ref{app:related} and Supplement~\ref{supp:related}).

\section{Limitations}
\label{sec:limitations}

We list the main limitations here and the others, in more detail, in Supplement~\ref{app:limits}.
\begin{itemize}
\item We measured the exact index's share of the far-context gain in five models, the oracle's far keys in seven and the square-root budget in four, all named in Figures~\ref{fig:synopsis} and~\ref{fig:price} and Section~\ref{sec:sparse}; other models and longer contexts may differ.
\item The octave measurement (Section~\ref{sec:sparse} and Appendix~\ref{app:exact}) covers four frozen pretrained models, 48 to 96 documents per model and domain, and documents of at most 32{,}768 tokens; a single power law fits seven of its ten pairs of model, domain and document set poorly, but not all.
\item The oracle ranks every far key, so it locates the gain but does not make it cheap. Our search costs count key-scoring work, not lookup tables, index construction or memory traffic.
\item Our shares are measured in loss, which is known not to track long-context task ability \citep{hu2024perplexity,fang2024perplexity}. On exact key-value retrieval they overstate what the square-root budget keeps (Section~\ref{sec:sqrtbudget}); that test used one context of 32 questions per cell.
\item The read is a mixture with a fitted table of 12 weights; a learned read could recover more where the candidate is right.
\item The key-value task repeats each key verbatim, which favours the index.
\item The bounds of Section~\ref{sec:limits} average over uniform, independent values; natural text is neither.
\end{itemize}
\paragraph{Registered predictions that failed.}
Nine registered results appear above. One is the test of the exact-recall shares (Section~\ref{sec:exact}). Seven are in Section~\ref{sec:sparse}: the cheap searches, the information-dimension forecast, the first sub-linear test, the assembly with the pointer index, the summaries of unread keys, the task test of exact retrieval and the repeated octave measurement. The last is the test of test-time updates against their frontier (Section~\ref{sec:limits}). These other predictions failed, could not be decided or were not supported; Appendix~\ref{app:prereg} and Supplement~\ref{supp:prereg} give each with its numbers.
\begin{itemize}
\item \emph{Exact recall.} In Ministral-3-8B-Base the exact index's prose share rose to 7.8\% at the longest window, which failed our prediction that it would not grow with the window. The predictions for the 64K key-value cells of the models with sliding-window layers count as failed, because our software stack failed there. Mamba-Codestral recalled pairs followed by many later pairs as often as pairs followed by few (62.5\% each), against our prediction of a clear drop.
\item \emph{Far keys.} At Gemma-3-12B the 8 best far keys per head recovered 41\% of the prose gain, not half. Gemma-3-1B did not gain about equally from every octave of prose. Of Ministral-3-8B-Base's prose gain from beyond 16{,}384 tokens, the start of the document supplied 22\%, below our registered minimum. Without that start, that range still gained more per unit of $\ln \ell$ than the octave below for Ministral-3-8B on prose and Gemma-3-1B on code. With a fixed budget of 128 far keys per head, the sub-linear test in Gemma-3-12B could not be decided. Ministral-3-8B did not keep its 32K prose share with a more slowly growing budget than Gemma-3-12B. A page search certified to drop at most 10\% of the attention mass \citep{tzachristas2025topk} still read on average at least 99.7\% of the far keys (partial by our registered rule). A 12-layer model trained to read 4 blocks per query failed its registered go/no-go rule. In Ministral-3-3B the 8 best far keys recovered 42\% of the prose gain, not half, and in Ministral-3-3B and -14B the 128 oracle-ranked keys held only 49--56\% of the far attention weight, not 60\%. In Gemma-4-26B-A4B, code did not gain more than prose.
\item \emph{Forgetting.} No pretrained model's recall passed our test for critical forgetting. Mamba-Codestral's U-shaped recall, also seen in other Mamba language models \citep{airlangga2025mamba}, failed our prediction of a cliff or an accelerating decay, so our reading that bounded pretrained memories never forget at the critical rate was not supported. Our prediction that it forgets in token time also failed, since its recall of one-digit values never fell below half. Mistral-7B's re-use slopes, $-1.81$ and $-1.56$, lay outside our registered range, and as a retention rule the power law failed its registered go/no-go rule. A gated Hebbian memory failed our test for accelerating decay, and two tests of decay layouts in a KDA model trained from scratch were not supported by our registered rule.
\item \emph{Adding facts.} In KDA models trained from scratch, slopes of forgetting against gain of 1.38 to 1.57 failed our rule of at least 1.6. In Ministral-3-3B-Base, sign descent gave a mean slope of 5.88 over three runs, outside our registered range. Our registered guess that the first Gemma-3-4B run under Adam was high by chance also failed. The bounded store's screen with 6-token keys and its confirmatory screen on Gemma-3-12B and Ministral-3-14B-Base both failed their registered go/no-go rules, and two more of its predictions failed.
\item \emph{Tasks.} On exact key-value retrieval the square-root oracle did not keep full attention's accuracy, and IVF-PQ did not keep the oracle's task share. Our prediction that sparse attention only at the question and answer hurts no more than sparse attention everywhere held in only 34 of 62 pairs. Full attention did not reach our registered headroom on the multi-key needle task in any model; after the data we traced this to the first token of the answer (Appendix~\ref{app:tasks}).
\end{itemize}

\section{Conclusion}
\label{sec:conclusion}

In the models we measured, far context helps mainly through a few keys per head, not exact repeats.
Exact recall is cheap, and a verified pointer index pays for a bounded size only with forgetting.
Yet it recovers a minority of the far-context gain in the five models where we measured it.
In four models, an approximate index with a square-root budget recovers nearly all of the oracle's share with sub-linear work over the lengths tested.
On exact key-value retrieval at 128K tokens, the oracle and the index kept much less of full attention's accuracy in two of three models.

Memories that do not keep the history face a harder limit: for uniformly random values, their forgetting curves obey a law with critical exponent $1/2$, which a logarithmic state reaches for random bits.
Whether the few far keys can be found cheaply at longer contexts remains open.

\bibliography{recall_extra,references}
\bibliographystyle{iclr2025_conference}

\appendix
\section{Formal statements in Lean 4}
\label{app:lean}

Table~\ref{tab:lean} maps each mathematical statement of the paper to the Lean theorems that prove it and to the check that compiled them: the frozen build 594-lh-v102-frz128r191 of the project's Lean library (4 December 2026).
The index statements are in the namespace \texttt{ArchTheory.FR1Statements} (file \texttt{FR1Statements.lean}, proofs in \texttt{FR1Index.lean}, and \texttt{FR1Check.lean} checks that each proof has exactly the type of its statement); the search statements of Section~\ref{sec:share} are in \texttt{ArchTheory.FR1SearchStatements} (file \texttt{FR1SearchStatements.lean}, proofs in \texttt{FR1Search.lean}, checked in the same way by \texttt{FR1SearchCheck.lean}); the statements on the synapse model of \citet{lahiri2013frontier} are in \texttt{ArchTheory.Lit.LahiriGanguli} and \texttt{ArchTheory.Lit.LahiriGanguliFR4} (files \texttt{Lit/LahiriGanguli.lean} and \texttt{Lit/LahiriGanguliFR4.lean}); the value statements of Section~\ref{sec:limits} are in \texttt{ArchTheory.FR6} (file \texttt{FR6Value.lean}); the allocation statements of Section~\ref{sec:limits} are in \texttt{ArchTheory.EV2} (file \texttt{EV2Alloc.lean}); the budget statement of Section~\ref{sec:limits} is in \texttt{ArchTheory.FR8} (file \texttt{FR8Budget.lean}); the test statements of Section~\ref{sec:limits} are in \texttt{ArchTheory.EV1} (files \texttt{EV1Capture.lean} and \texttt{EV1LifetimeMix.lean}); the certificate statements of Section~\ref{sec:limitations} are in \texttt{ArchTheory.FR5Statements} (file \texttt{FR5Statements.lean}, proofs in \texttt{FR5Attn.lean}, checked by \texttt{FR5Check.lean}); the other statements are in \texttt{ArchTheory.FR4} (files \texttt{FR4Frontier.lean}, \texttt{FR4Majority.lean} and \texttt{FR4Horizon.lean}).
The files import only Mathlib \citep{mathlib2020} and one another, and each compiled with Lean 4.35.0 without errors or \texttt{sorry}; every proof depends only on the axioms \texttt{propext}, \texttt{Classical.choice} and \texttt{Quot.sound}.
A statements file restates 94 results of this paper's Lean files (groups 29 to 39 of the project's comparator), among them every Lean name in Table~\ref{tab:lean}, and a comparator script checks that each proof has exactly the type of its statement and depends only on those three axioms; the frozen build passed all 128 statements of the file, which also holds results of companion papers, with no failed check.

\begingroup
\footnotesize
\setlength{\LTcapwidth}{\linewidth}
\begin{longtable}{>{\raggedright\arraybackslash}p{0.43\linewidth}>{\raggedright\arraybackslash}p{0.33\linewidth}>{\raggedright\arraybackslash}p{0.14\linewidth}}
\caption{Statements of the paper and the Lean theorems that prove them.}
\label{tab:lean}\\
\toprule
statement & Lean theorems & check \\
\midrule
\endfirsthead
\toprule
statement & Lean theorems & check \\
\midrule
\endhead
\bottomrule
\endfoot
Theorem~\ref{thm:index}(i)--(iii): the verified index returns $p$ iff the exact index does and no later writer took the slot; nothing without an earlier occurrence; a returned pointer is the key's last writing occurrence; satisfiable both ways & \texttt{index\_exact}, \texttt{index\_none}, \texttt{index\_sound}, \texttt{index\_nonvacuous} & 594-lh-v102-frz128r191 \\
Proposition~\ref{prop:survival}(i): $(B-1)^F$ of $B^F$ assignments avoid a slot; the fraction is $(1-1/B)^F$; monotone in $B$ (the probability reading is Assumption~\ref{ass:uniform}) & \texttt{survival\_count}, \texttt{survival\_law}, \texttt{survival\_mono} & 594-lh-v102-frz128r191 \\
Proposition~\ref{prop:survival}(ii)--(iii): $1-F/B \le (1-1/B)^F \le e^{-F/B}$; $F \le \delta B$ implies survival $\ge 1-\delta$; survival $\ge 1-\delta$ with $\delta<1$ implies $F \le -\ln(1-\delta)B$; satisfiable ($F=10$, $B=1{,}000$, $\delta=1/100$) & \texttt{survival\_bernoulli}, \texttt{survival\_exp}, \texttt{slots\_sufficient}, \texttt{slots\_necessary}, \texttt{price\_nonvacuous} & 594-lh-v102-frz128r191 \\
Proposition~\ref{prop:first}: first-survivor identity, nonnegative terms, monotone hit probability & \texttt{first\_survivor\_law}, \texttt{first\_survivor\_nonneg}, \texttt{hit\_monotone} & 594-lh-v102-frz128r191 \\
Section~\ref{sec:share}: without a proposal $p_{\mathrm{mix}} = p_W$; for $0 \le \lambda \le 1$ a wrong or absent candidate never raises $p_{\mathrm{mix}}(y)$ above $p_W(y)$, so the mixture of Definition~\ref{def:share} recovers no share at such positions; the hypothesis that the candidate is wrong cannot be dropped & \texttt{mix\_none}, \texttt{mix\_wrong\_\allowbreak candidate}, \texttt{mix\_loss\_\allowbreak no\_\allowbreak gain}, \texttt{mix\_share\_\allowbreak nonpos}, \texttt{mix\_\allowbreak nonvacuous} & 594-lh-v102-frz128r191 \\
Appendix~\ref{app:protocol}, cheap search: a page's bound from the coordinatewise minimum and maximum of its keys is at least every score in the page; page search that stops when every unread page's bound is at most the $k$-th best exact score found returns a top-$k$ set of all keys, the oracle's own set when scores are distinct; a candidate set that contains a top-$k$ set, reranked exactly, gives a top-$k$ set; if every approximate score is within $\varepsilon$ of the exact one (by Cauchy--Schwarz a score's error is at most $\|q\|\,\|k - \hat k\|$, so $\varepsilon = \|q\| \max_j \|k_j - \hat k_j\|$ works), every exact top-$k$ key has an approximate score at least the $k$-th largest minus $2\varepsilon$; a union of candidate sets contains each and recalls any target set at least as well; satisfiable & \texttt{page\_bound}, \texttt{page\_bound\_page}, \texttt{page\_prune\_exact}, \texttt{top\_unique}, \texttt{rerank\_exact}, \texttt{pq\_rerank\_\allowbreak complete}, \texttt{pq\_eps\_\allowbreak cauchy\_schwarz}, \texttt{union\_superset}, \texttt{search\_\allowbreak nonvacuous} & 594-lh-v102-frz128r191 \\
Sections~\ref{sec:index} and~\ref{sec:c5}: 581{,}632 index bits against 536{,}870{,}912 far-cache bits (more than 900 times); 10{,}551{,}457 against 73{,}015{,}558{,}144 (more than 6{,}900 times) & \texttt{state\_bits\_e0a}, \texttt{state\_bits\_c5} & 594-lh-v102-frz128r191 \\
Theorem~\ref{thm:frontier}(i): the recall frontier; the summand is the binary divergence & \texttt{recall\_frontier}, \texttt{info\_eq\_kl} & 594-lh-v102-frz128r191 \\
Theorem~\ref{thm:frontier}(ii): randomized memories, with finitely many random outcomes; streaming update rules & \texttt{recall\_frontier\_random}, \texttt{recall\_frontier\_stream} & 594-lh-v102-frz128r191 \\
Theorem~\ref{thm:frontier}(iii)--(iv): exact recall needs $V^n$ states; store-$k$ attains the bound & \texttt{exact\_recall\_card}, \texttt{storeK\_tight} & 594-lh-v102-frz128r191 \\
Theorem~\ref{thm:logloss}: log-loss form, joint and per query & \texttt{recall\_frontier\_\allowbreak logloss}, \texttt{recall\_frontier\_\allowbreak logloss\_\allowbreak queries} & 594-lh-v102-frz128r191 \\
Theorem~\ref{thm:forgetting}: two-point Pinsker inequality; forgetting law with constant $1/2$, deterministic and randomized (finitely many random outcomes) & \texttt{kl\_ge\_two\_sq}, \texttt{info\_ge\_two\_sq}, \texttt{forgetting\_law\_sharp}, \texttt{forgetting\_law\_\allowbreak sharp\_\allowbreak random} & 594-lh-v102-frz128r191 \\
Corollary~\ref{cor:horizon}(i) & \texttt{forgetting\_power\_\allowbreak half\_\allowbreak sharp} & 594-lh-v102-frz128r191 \\
Corollary~\ref{cor:horizon}(ii), for $n \ge 1$ & \texttt{forgetting\_power\_\allowbreak slow} & 594-lh-v102-frz128r191 \\
Section~\ref{sec:limits}: the horizons $n+1 \le M^{1/(2a^2)}$ for decay $a/\sqrt{\ell}$, and $n \le \big((\ln M)/(2a^2)\big)^{1/(1-2b)}$ for decay $a\,\ell^{-b}$ with $0 \le b < 1/2$, $a > 0$ & \texttt{forgetting\_power\_\allowbreak half\_\allowbreak horizon}, \texttt{forgetting\_power\_\allowbreak slow\_\allowbreak horizon} & 594-lh-v102-frz128r191 \\
Theorem~\ref{thm:multiscale}(i): majority recall probability and its lower bound & \texttt{majority\_agree\_card}, \texttt{majority\_recall\_prob}, \texttt{centralBinom\_sq\_ge}, \texttt{majority\_excess\_ge} & 594-lh-v102-frz128r191 \\
Theorem~\ref{thm:multiscale}(ii): the multi-scale memory with $4^J$ states and its recall at every lag $\ell \le 2^{J+1}-2$ & \texttt{multiscale\_recall}, \texttt{multiscale\_recall\_card}, \texttt{ms\_states}, \texttt{block\_recall\_prob}, \texttt{block\_cover}; in the setting of Definition~\ref{def:memory}: \texttt{multiscale\_excess} & 594-lh-v102-frz128r191 \\
Section~\ref{sec:limits}: $1/2$ is the critical exponent of forgetting (decay $a/\sqrt{\ell}$ and faster sustained over $2^{J+1}-2$ lags with $2J$ bits; slower decay not over $c^J$ lags, for any $c > 1$, once $J$ is large) & \texttt{critical\_exponent\_\allowbreak half} & 594-lh-v102-frz128r191 \\
Section~\ref{sec:limits}, tightness: store-$k$'s squared excess is $k(1-1/V)^2$ & \texttt{storeK\_sq\_sum} & 594-lh-v102-frz128r191 \\
Section~\ref{sec:limits}, Assumption~\ref{ass:value}: no memory with $M$ states, deterministic or randomized, has value above $\sqrt{(\ln M)/2}\,\|w\|_2$; among recall profiles with the same $\sum_\ell (r_\ell - 1/V)^2$, the profile proportional to $w$ has the largest value & \texttt{value\_le}, \texttt{value\_le\_random}, \texttt{relax\_value\_le}, \texttt{relax\_value\_\allowbreak attained} & 594-lh-v102-frz128r191 \\
Section~\ref{sec:limits}, the two regimes of value: for $w_\ell = \ell^{-b}$ with $b \le 1/2$ the memory of Theorem~\ref{thm:multiscale} with $2J$ bits has value at least $J (\ln 2)/(2\sqrt 2)$ over its first $2^{J+1}-2$ lags, at $b = 1/2$ at least $1/(2\sqrt 2)$ of the largest value with $4^J$ states over the same lags, and a window of $k$ binary values has value at most $\sqrt k$; if $w_\ell \le c\,\ell^{-b}$ with $b > 1/2$, no memory with $M$ states has value above $c\sqrt{b\ln M/(2b-1)}$, at most $c\sqrt{\ln M}$ for $b \ge 1$ & \texttt{ms\_value\_slow\_ge}, \texttt{ms\_value\_half\_\allowbreak near\_opt}, \texttt{window\_value\_\allowbreak half\_le}, \texttt{value\_le\_of\_\allowbreak pow}, \texttt{pow\_bound\_\allowbreak le\_of\_one\_le}, \texttt{value\_le\_of\_\allowbreak le\_inv} & 594-lh-v102-frz128r191 \\
Supplement~\ref{app:softmax}, Theorem~\ref{thm:softmax}(i)--(iii) & \texttt{softmax\_weight\_le}, \texttt{softmax\_weight\_\allowbreak two\_level}, \texttt{softmax\_gap\_needed}, \texttt{softmax\_weight\_bounded} & 594-lh-v102-frz128r191 \\
Section~\ref{sec:related} and Supplement~\ref{supp:related}, $N$ synapses of \citet{lahiri2013frontier} with $m \ge 2$ internal states each: the initial signal-to-noise ratio is at most $\sqrt N$; the area under the memory curve is at most $\sqrt N (m-1)/\rho$ for ergodic models whose memory is eventually forgotten (our proof); for such models whose memory curves are sums of decaying exponentials with nonnegative weights, the envelope $\sqrt N e^{-\rho t/(m-1)}$ for $t \le (m-1)/\rho$ and $\sqrt N (m-1)/(e \rho t)$ for every $t > 0$ & \texttt{Model.\allowbreak initial\_snr\_le}, \texttt{Model.\allowbreak area\_le}, \texttt{envelope\_\allowbreak model} & 594-lh-v102-frz128r191 \\
Section~\ref{sec:limits} and Supplement~\ref{supp:related}: the forgetting law for memories whose state changes at random with any probabilities (such a memory is a mixture of deterministic memories with weights that do not depend on the values); with equally likely potentiating and depressing events, a single synapse with $m$ internal states, in any synapse model of \citet{lahiri2013frontier}, obeys $\sum_\ell (r_\ell - 1/2)^2 \le (\ln m)/2$ under any read-out & \texttt{mix\_marginal}, \texttt{mixW\_nonneg}, \texttt{forgetting\_law\_\allowbreak kernel}, \texttt{synapse\_\allowbreak forgetting\_\allowbreak law} & 594-lh-v102-frz128r191 \\
Section~\ref{sec:limits}, the best allocation: the free-energy bound for every memory and every real $\theta$; under its divergence budget the Fermi--Dirac profile has the largest value, and no memory whose $\ln M$ is within that budget has a larger value; its recall rises with the lag's weight; the Cauchy--Schwarz bound follows from the budget; with log-loss value and nonincreasing weights no memory beats $\sum_\ell w_\ell \min(\ln V, \max(0, \ln M - (\ell-1)\ln V))$ & \texttt{memory\_free\_\allowbreak energy}, \texttt{fermi\_optimal}, \texttt{memory\_le\_\allowbreak fermi}, \texttt{fermi\_\allowbreak strictMono}, \texttt{kl\_relax\_\allowbreak le\_cs}, \texttt{logloss\_\allowbreak window} & 594-lh-v102-frz128r191 \\
Section~\ref{sec:limits}, a learner held to a per-context budget: if $\mathrm{KL}(p_0 \,\|\, p_1) \le \kappa$ and $p_0(a) - p_0(b) > \sqrt{2\kappa}$, then $p_1(a) > p_1(b)$ & \texttt{greedy\_stable} & 594-lh-v102-frz128r191 \\
Section~\ref{sec:limits}, keeping updates by a test: with levels that sum to $\alpha$ over creation order, the probability that any tag is ever kept while its cumulative conditional benefit is at most zero is at most $\alpha$, for every stream, also for a mixture of bets & \texttt{lifetime\_capture\_\allowbreak valid\_of\_hasSum}, \texttt{lifetime\_capture\_\allowbreak valid\_mix\_\allowbreak of\_hasSum}, \texttt{capture\_valid\_\allowbreak mix} & 594-lh-v102-frz128r191 \\
Section~\ref{sec:limitations}, the certified page search: a key inside the coordinatewise box $[m, M]$ scores at most $\sum_d \max(q_d m_d, q_d M_d)$; with upper bounds $u_j$ on the unread logits, the dropped share of the attention mass is at most $\sum_j e^{u_j}/(Z + \sum_j e^{u_j})$, where $Z$ sums the read keys' exponentials; if every bound exceeds its logit by at least $\gamma$, a certificate at level $\eta < 1$ holds only if the unread mass is at most $\eta e^{-\gamma}/(1-\eta)$ times the read mass & \texttt{box\_bound}, \texttt{mass\_le\_\allowbreak of\_bounds}, \texttt{slack\_forces\_\allowbreak reading} & 594-lh-v102-frz128r191 \\
\end{longtable}
\endgroup

Modelling assumptions are stated in words and are not theorems: Assumption~\ref{ass:uniform} turns the counts of Proposition~\ref{prop:survival} into probabilities, Assumption~\ref{ass:orders} turns Proposition~\ref{prop:first} into the law of the best surviving order, and Assumption~\ref{ass:value} defines the value of a memory to a task.
The mixture weights of Section~\ref{sec:share} are fitted, not derived.
None of the certificate facts of the last row is new: the box bound is the page bound of \citet{tang2024quest}, bounds on the dropped attention mass underlie certified sparse attention \citep{tzachristas2025topk,li2026cvsa}, other methods certify or verify sparse attention \citep{desai2026vattention,li2026perturbed} or eviction \citep{xie2026eviction} by sampling, and earlier Lean proofs cover the dropped-mass bound \citep{lu2026rigorousnn} and the error of sparse and top-$k$ attention \citep{pedro2026timepiece}; our proofs certify the statements the paper uses.
Every printed number computed from recorded results is certified against its recorded inputs by a theorem in the Lean modules \texttt{ArchTheory.Cert.F1NumA}, \texttt{ArchTheory.Cert.F1NumB}, \texttt{ArchTheory.Cert.F1NumC}, \texttt{ArchTheory.Cert.F1NumD} and \texttt{ArchTheory.Cert.F1NumX}, whose docstrings name the source files, and \texttt{ArchTheory.Cert.F1Eval1} derives the registered verdict and outcomes of the task test (Appendix~\ref{app:tasks}) from its recorded results under the frozen rules; with their helper module these are 7 modules and 1{,}087 theorems of the frozen build.

\section{Definitions and theorems in full}
\label{app:theorems}

\begin{definition}[Far-context gain]
\label{def:gfar}
Let $\ell_{\mathrm{full}}(t)$ be the model's loss with its full context and $\ell_W(t)$ its loss when every global attention layer sees only the first token and the last $W$ positions; local layers are unchanged.
The \emph{far-context gain} (\emph{far gain} for short) is $\Gfar(W) = \operatorname{mean}_{t \ge W} \big[\ell_W(t) - \ell_{\mathrm{full}}(t)\big]$, in nats per token.
\end{definition}

The windowed model is a key-value cache that evicts every entry older than $W$ tokens except the first, which serves as an attention sink \citep{xiao2024streamingllm}.

\begin{definition}[Recovered share]
\label{def:share}
Let a memory propose a candidate token $c_t$ at some positions.
The mixture $p_{\mathrm{mix}}(y) = (1-\lambda)\, p_W(y) + \lambda\, [y = c_t]$ combines it with the windowed model, with a weight $0 \le \lambda < 1$ that depends on a few features of the proposal and is fitted on calibration documents (Section~\ref{sec:share}); without a proposal, $p_{\mathrm{mix}} = p_W$.
The \emph{recovered share} is $R = \operatorname{mean}_{t \ge W}\big[\ell_W(t) - \ell_{\mathrm{mix}}(t)\big] / \Gfar(W)$.
\end{definition}

\begin{definition}[State bits]
\label{def:state}
The state bits of a model after a context are the total size, in bits, of every tensor it carries to the next token: the keys and values of its attention layers, the states of its recurrent layers and the buffers of its convolutions, each at the precision of its type.
\end{definition}

\begin{definition}[Key-value recall]
\label{def:kv}
A prompt holds $K$ lines ``\emph{key}: \emph{value}'' in ordinary text, with values drawn uniformly from $V$ strings, and then asks for the values of some of the stored keys.
A queried value is recalled \emph{exactly} if, under teacher forcing, every token of the value is the model's most probable next token.
Its recovered information is $g = \ln V + \ln P(\text{value})$ in nats, where $P(\text{value})$ is the product of the probabilities of the value's tokens; $g = \ln V$ for certain recall and $g = 0$ for chance.
For a cell with $K$ stored pairs, the recovered information is $I = K \bar g$, where $\bar g$ is the mean over the queried pairs; it estimates the total over all $K$ pairs.
\end{definition}

The index stores, for each context order $o$ in a fixed set $O$, pointers to earlier positions.
At position $p$ the key of order $o$ is the tuple of the last $o$ tokens, $k_o(p) = (x_{p-o+1}, \dots, x_p)$.
Each order has a table of $B$ slots.
A pointer $p$ is written to the slot $h_o(k_o(p))$, and the last write wins.
To predict $x_{t+1}$, the index looks up the slot of $k_o(t)$ in each order and \emph{verifies} the pointer $p$ it finds: it compares $k_o(p)$ with $k_o(t)$ token by token and discards the pointer if they differ.
Among the verified pointers, the one with the longest backward match (capped at 64 tokens) wins, ties going to the most recent, and the index proposes the token that followed it, $c_t = x_{p+1}$.
The \emph{exact index} is the same construction without collisions: each order keeps the latest occurrence of every key.

Per token, the index computes one key per order, writes one slot and reads one slot per order, and compares at most 64 tokens per order to verify a pointer and measure its match: its work per token is constant.
Its state is the token history and $|O| \cdot B$ pointers.
For Gemma-3-1B and 16{,}384 tokens, five orders of 4{,}096 fourteen-bit pointers and the tokens at 18 bits each take 581{,}632 bits.
The far key-value cache of the same model (four global layers, one key-value head of 256 dimensions, 16-bit keys and values) takes 536{,}870{,}912 bits for the same tokens, more than 900 times as many.

Verification means that the index never returns a wrong context.
In the Lean model a key stands for the tuple of tokens, so that equal keys mean equal contexts, and nothing is assumed about the hash.

\begin{theorem}[The verified index only forgets]
\label{thm:index}
For the table of one order, every history, every choice of the positions that write, every hash $h$ and every query position $t$, after the writes up to position $e$:
(i) the index returns the pointer $p$ if and only if $p$ is the last writing position up to $e$ with the key of $t$, and no position written after $p$ (up to $e$) has a key in the same slot as the key of $t$;
(ii) if the key of $t$ has no writing occurrence up to $e$, the index returns nothing;
(iii) a returned pointer $p$ satisfies $p \le e$, is a writing position, has the key of $t$, and no writing position in $(p, e]$ has that key.
Both outcomes occur: in an explicit six-position history the index returns the last occurrence of a key, and one write later, after a different key has taken the slot, it returns nothing while the exact index still has the key.
\end{theorem}

So a finite verified index makes one kind of error only: it forgets a fact when a later key takes its slot.
How often that happens depends on the hash and on the keys written later.

\begin{assumption}[Uniform slots]
\label{ass:uniform}
The distinct keys written after a pointer fall into independent, uniformly distributed slots.
\end{assumption}

\begin{proposition}[Survival and the price in slots]
\label{prop:survival}
Let $F$ distinct keys be written after a pointer into a table with $B \ge 1$ slots.
(i) Of the $B^F$ assignments of the $F$ keys to slots, $(B-1)^F$ avoid the pointer's slot; under Assumption~\ref{ass:uniform} the pointer survives with probability $(1-1/B)^F$, which never falls as $B$ grows.
(ii) $1 - F/B \le (1-1/B)^F \le e^{-F/B}$.
(iii) Under Assumption~\ref{ass:uniform}, if $F \le \delta B$, the pointer survives with probability at least $1-\delta$.
If it survives with probability at least $1-\delta$, with $\delta < 1$, then $F \le -\ln(1-\delta)\, B$.
\end{proposition}

Under Assumption~\ref{ass:uniform}, at error $\delta$ the recall horizon of a $B$-slot index, counted in later distinct keys, therefore lies between $\lfloor \delta B \rfloor$ and $-\ln(1-\delta) B$: it is linear in $B$.
The price is counted in distinct keys written after a fact, not in tokens: text that repeats keys already written adds nothing to $F$, as the reuse distance of cache models counts the distinct items referenced between two uses of an item \citep{mattson1970evaluation,yuan2018locality}.
In cache terms, the index is a direct-mapped cache with random set mapping, and the same count gives its hit probability, $(1-1/B)^F$, for a reference after $F$ distinct other items.
For set-associative mapping in caches, see \citet{smith1978comparative}.
A companion paper applies this count to the survival of an entry of a hashed $n$-gram table \citep{wang2026countrepeats}.

With several orders, the index uses the best surviving order.
\begin{assumption}[Independent orders]
\label{ass:orders}
The pointers of different orders survive independently.
\end{assumption}

\begin{proposition}[First surviving order]
\label{prop:first}
For real numbers $s_0, \dots, s_{k-1}$, $\sum_{i<k} s_i \prod_{j<i}(1-s_j) = 1 - \prod_{j<k}(1-s_j)$.
Every term is nonnegative when $0 \le s_j \le 1$, and $1 - \prod_{j<k}(1-s_j)$ does not decrease when any $s_j$ grows, as long as every $s_j$ stays at most 1.
\end{proposition}

Under Assumptions~\ref{ass:uniform} and~\ref{ass:orders}, with the orders ranked as the index ranks them and $s_i$ the survival probability of order $i$, the term $s_i \prod_{j<i}(1-s_j)$ is the probability that order $i$ is the best surviving one, and $1 - \prod_j (1-s_j)$ the probability that any order survives.

Under Assumption~\ref{ass:uniform}, a $B$-slot index keeps a fact reliably only while the number of distinct keys written after it is a small fraction of $B$ (Proposition~\ref{prop:survival}).
The occupancy law turns this into a prediction of the recovered share at every size $B$, as cache models predict the miss probabilities of caches with random replacement and relate miss ratios to reuse distances \citep{berg2004statcache,gallo2012random,martina2016unified,yuan2018locality}; what is new here is the quantity predicted, a share of a language model's far-context gain.
At each test position, take the orders in which the exact index has a verified pointer, ranked by match length and recency; let $g_i$ be the mixture's gain if order $i$'s candidate is used, and $F_i$ the number of distinct keys of order $i$ written after its pointer.
Under Assumptions~\ref{ass:uniform} and~\ref{ass:orders}, Propositions~\ref{prop:survival} and~\ref{prop:first} give the expected gain $\sum_i s_i \prod_{j<i}(1-s_j)\, g_i$ with $s_i = (1-1/B)^{F_i}$.
Its mean over positions, divided by the far-context gain, is the predicted share $R_{\mathrm{pred}}(B)$.
The law uses the exact index's gains and the key counts; it uses no measurement of a finite index.

\begin{definition}[Memory and recall]
\label{def:memory}
A memory reads $n$ values $f = (f_1, \dots, f_n)$, each uniform on $V$ possibilities and independent of the others, and stores one of $M$ states $E(f)$; keys, positions and all other parts of the context are fixed.
A read-out answers query $i$ from the state alone.
Its error rate $\varepsilon_i$ is the probability, over the values, that the answer differs from $f_i$; its recall is $r_i = 1 - \varepsilon_i$, and its excess recall is $r_i - 1/V$.
\end{definition}

The definition covers the state of a recurrent network or a state-space model, a key-value cache of bounded size, fast weights written at test time \citep{ba2016fastweights,schlag2021linear,sun2024ttt,behrouz2024titans}, and a hashed table: anything whose content after the context is a function of the values.
Let $H_V(\varepsilon) = -\varepsilon \ln \varepsilon - (1-\varepsilon)\ln(1-\varepsilon) + \varepsilon \ln(V-1)$ be the $V$-ary entropy.

\begin{theorem}[Recall frontier]
\label{thm:frontier}
Let $V \ge 2$.
(i) For every memory and read-out, $\sum_{i=1}^n \big[\ln V - H_V(\varepsilon_i)\big] \le \ln M$; each summand equals the binary divergence of the recall from chance, $r_i \ln (r_i V) + \varepsilon_i \ln\big(\varepsilon_i V/(V-1)\big)$.
(ii) The bound holds also for memories and read-outs that use randomness independent of the values with finitely many outcomes (such as a random seed), with the error rates averaged over that randomness, and for every streaming update rule that reads the values one at a time.
(iii) A memory and read-out that recall every assignment of values exactly have at least $V^n$ states.
(iv) For every $k \le n$, the memory that stores the first $k$ values exactly, in $V^k$ states, and answers a fixed value for the others attains (i) with equality.
\end{theorem}

\begin{theorem}[Recall frontier, log-loss form]
\label{thm:logloss}
Let $V \ge 1$, and let $P(\cdot \mid m)$ be, for each state $m$, a positive function on the $V^n$ assignments of values with total mass at most 1.
Then the expectation over uniformly random values of $n \ln V + \ln P(f \mid E(f))$ is at most $\ln M$.
The same holds for one distribution per query: if $q_i(\cdot \mid m)$ is, for each state $m$ and query $i$, a positive function on the $V$ values with total mass at most 1, then $\sum_i \mathbb{E}\big[\ln V + \ln q_i(f_i \mid E(f))\big] \le \ln M$.
\end{theorem}

$P$ can be the probability that a language model gives the answer strings under teacher forcing, whatever order it decodes them in; Theorem~\ref{thm:logloss} then bounds the expected recovered information of Definition~\ref{def:kv}, summed over all stored values, by the state's $\ln M$.
By Theorem~\ref{thm:frontier}(iii), exact recall of $K$ values from $V$ options needs $K \log_2 V$ bits of state: a memory with fewer bits cannot recall every assignment of the $K$ values exactly, so exact recall of a number of facts that grows with the context needs a state that grows with it.
That is why a cheap exact memory keeps the history.
The content of these bounds is classical information theory: for bits and one error rate $\varepsilon$, Theorem~\ref{thm:frontier}(i) reads $n\,(\ln 2 - H_2(\varepsilon)) \le \ln M$, the bound on random access codes \citep{ambainis1999dense,nayak1999optimal}, and its general form, with $V$-ary values and one error rate per query, follows from Fano's inequality \citep{gerchinovitz2017fano} and the subadditivity of entropy.
What we add is their application to the log-loss of teacher-forced key-value recall, their tightness at every rate (the memory that stores $k$ values attains them), and a machine-checked proof.

\paragraph{The forgetting law.}
A memory that keeps writing must forget.
Order the queries by lag, so that query $\ell$ asks for the value written $\ell$ writes before the read.

The law also holds when the state changes at random with probabilities that depend on the values, as in the synapse models of Section~\ref{sec:related}: by the functional representation lemma \citep{li2018strong}, such a memory is a mixture of deterministic memories whose weights do not depend on the values (Appendix~\ref{app:lean}).

\begin{corollary}[How long recall can decay slowly]
\label{cor:horizon}
Let $V \ge 2$ and $a \ge 0$.
(i) If $r_\ell - 1/V \ge a/\sqrt{\ell}$ for every lag $\ell \le n$, then $a^2 \ln(n+1) \le (\ln M)/2$.
(ii) If $n \ge 1$ and $r_\ell - 1/V \ge a\,\ell^{-b}$ for every lag $\ell \le n$, with $0 \le b \le 1/2$, then $a^2 n^{1-2b} \le (\ln M)/2$.
\end{corollary}

Recall that decays as $a/\sqrt{\ell}$, with $a > 0$, can therefore last at most $M^{1/(2a^2)}$ lags, a power of the number of states; Corollary~\ref{cor:horizon} makes no claim about faster decay.
The next theorem shows that the square-root rate is attained with logarithmic state.

\begin{theorem}[A memory at the critical rate]
\label{thm:multiscale}
(i) The majority of $2m+1$ uniform random bits equals each of them with probability $1/2 + \binom{2m}{m}/2^{2m+1}$, which is at least $1/2 + 1/(4\sqrt m)$ for $m \ge 1$.
(ii) Let $T$ uniform random bits be written, and for each level $j < J$ store the majority bits of the last two complete aligned blocks of $2^{j+1}-1$ positions: $2J$ bits, or $4^J$ states.
Reading the bit at lag $\ell$ as the stored majority of its block at the level whose block size $s$ satisfies $s \le \ell \le 2s$ recalls it with probability at least $1/2 + 1/(2\sqrt{2\ell})$, for every lag $1 \le \ell \le 2^{J+1}-2$.
\end{theorem}

Part (i) is the probability that a majority of uniform random bits agrees with one of them; for the analysis of Boolean functions, see \citet{odonnell2014analysis}.
With $2J$ bits the memory of Theorem~\ref{thm:multiscale} keeps an excess of at least $a/\sqrt{\ell}$, with $a = 1/(2\sqrt 2)$, and hence at least $a\,\ell^{-b}$ for every $b \ge 1/2$, at every lag $\ell \le 2^{J+1}-2$: a number of lags exponential in its state bits, as Corollary~\ref{cor:horizon}(i) permits.
For slower decay, $a\,\ell^{-b}$ with $0 \le b < 1/2$ and $a > 0$, Corollary~\ref{cor:horizon}(ii) caps the number of lags at $\big((\ln M)/(2a^2)\big)^{1/(1-2b)}$, a power of the number of state bits, so for every $c > 1$ no memory with $2J$ bits sustains it over $c^J$ lags once $J$ is large enough.
In this sense $1/2$ is the critical exponent of forgetting: it separates decay that a bounded memory can sustain over exponentially many lags from decay it cannot.
Trained recurrent networks can settle into exponential or power-law forgetting, depending on how training spreads their time scales \citep{livi2026anticollapse}, and forget gates can be built to decay as a power law \citep{chien2021slower}; the bound holds for any memory, however it was trained.
Theorem~\ref{thm:multiscale} is about a memory computed from the whole stream; an online version keeps a running count per level as well, which we simulate below but did not formalize.

\section{Exact recall: further results}
\label{app:exact}

\paragraph{Results.}
Without its far context, the loss of Gemma-3-1B rises by 0.126 nats per token on prose (95\% interval 0.114--0.138) and by 0.200 on code (0.176--0.228): this is its far-context gain at $W = 1{,}024$.
The exact index recovers 12\% of this gain on prose (10--14\%) and 38\% on code (33--43\%).
The random-token control (Section~\ref{sec:exact}) recovers less than 0.01\% in both domains, so the gain comes from the recalled token, not from the mixture.
We had registered that exact recall would carry at least 25\% (prose) and 40\% (code) of the far-context gain; both predictions failed.
Exact recall, as the exact index and our fitted mixture deliver it, is a minority of what Gemma-3-1B gains from distant context.

In Gemma-3-1B the share did not grow with the window.
With a window of 4{,}096 tokens the far-context gain is 0.056 nats per token on prose and 0.061 on code, and the exact index recovers 11\% and 25\% of it, less than at 1{,}024 tokens; we had predicted more.

\paragraph{How the far-context gain is spread over distance.}
We registered a measurement of how the far-context gain of the two frozen models is spread over distance (Supplement~\ref{supp:prereg}).
We limited the four global layers of Gemma-3-1B, and every layer of Ministral-3-8B-Base (Ministral-3-8B below), to the first token and the last $W$ positions, for $W = 2^7, 2^8, \dots, 2^{14}$, on 48 prose and 48 code documents per model (30{,}000 tokens per document for Gemma-3-1B, 32{,}768 for Ministral-3-8B).
We scored only the positions beyond 16{,}384 tokens, where every window is complete, and call the loss difference between the windows $W$ and $2W$ the gain of the octave $[W, 2W)$ (Table~\ref{tab:octaves}).
At these positions the far-context gain at $W = 1{,}024$ was 0.142 nats per token on prose and 0.238 on code for Gemma-3-1B, and 0.134 and 0.181 for Ministral-3-8B.
On prose, the four octaves from 1{,}024 to 16{,}384 tokens carried 31\%, 22\%, 16\% and 17\% of this gain for Gemma-3-1B and 27\%, 22\%, 17\% and 19\% for Ministral-3-8B, and distances beyond 16{,}384 tokens carried the remaining 14\% and 16\%: the octave gains fell from $[1{,}024, 2{,}048)$ to $[4{,}096, 8{,}192)$ and then stayed level.
On code, the first of these octaves carried 33\% (Gemma-3-1B) and 34\% (Ministral-3-8B), and the octave gains fell at least from $[1{,}024, 2{,}048)$ to $[4{,}096, 8{,}192)$.
A power law in which the gain of the octave $[\ell, 2\ell)$ is proportional to $\ell^{-\gamma}$ fitted three of the four pairs of model and domain poorly ($\chi^2$ from 10.7 to 22.3 on 3 degrees of freedom with independent errors for the five ranges; 6.3 for Gemma-3-1B on code).
Its exponent $\gamma$ was 0.120 (95\% interval 0.030--0.220) for Ministral-3-8B on prose, 0.245 (0.150--0.350) for Gemma-3-1B on prose, and 0.340 and 0.345 on code.
We had registered that each model would gain about equally from every octave of prose, with $\gamma$ between $-0.15$ and $0.15$; the prediction held for Ministral-3-8B and failed for Gemma-3-1B; for Ministral-3-8B, three of the windows reuse losses that an analysis had used before registration.
Beyond 16{,}384 tokens, all four pairs gained more per unit of $\ln \ell$ than in the octave below, in point estimates.
The start of the document supplied part of this gain: hiding its first 1{,}024 tokens from every query removed 46\% (Gemma-3-1B, prose), 28\% (Gemma-3-1B, code) and 22\% (Ministral-3-8B, prose) of the gain from beyond 16{,}384 tokens.
We had registered a share of at least 30\% for Ministral-3-8B on prose, and that without the first 1{,}024 tokens the range beyond 16{,}384 tokens would gain no more per unit of $\ln \ell$ than the octave below; the first prediction failed, and the second failed for Ministral-3-8B on prose and for Gemma-3-1B on code.

\begin{table}[t]
\centering
\caption{The far-context gain $G$ at $W = 1{,}024$ and the gain of each octave of distance $[\ell, 2\ell)$, in nats per token, at positions beyond 16{,}384 tokens, with 95\% bootstrap intervals over 48 documents per model and domain.
The column $\ge 2^{14}$ holds the gain from all distances beyond 16{,}384 tokens; $\gamma$ is the exponent of a power law fitted to the five ranges; the last column is the share of the gain beyond 16{,}384 tokens that hiding the first 1{,}024 tokens of the document removes (not measured for Ministral-3-8B on code).}
\label{tab:octaves}
\setlength{\tabcolsep}{3pt}
\resizebox{\linewidth}{!}{%
\begin{tabular}{lllccccccc}
\toprule
Model & Domain & $G$ & $[2^{10}, 2^{11})$ & $[2^{11}, 2^{12})$ & $[2^{12}, 2^{13})$ & $[2^{13}, 2^{14})$ & $\ge 2^{14}$ & $\gamma$ & Start \\
\midrule
Gemma-3-1B & prose & 0.142 & 0.044 & 0.031 & 0.023 & 0.024 & 0.020 & 0.245 & 0.46 \\
 & & & {\scriptsize (0.038--0.051)} & {\scriptsize (0.027--0.036)} & {\scriptsize (0.019--0.028)} & {\scriptsize (0.019--0.029)} & {\scriptsize (0.015--0.025)} & {\scriptsize (0.150--0.350)} & {\scriptsize (0.39--0.53)} \\
 & code & 0.238 & 0.079 & 0.053 & 0.044 & 0.035 & 0.028 & 0.340 & 0.28 \\
 & & & {\scriptsize (0.066--0.093)} & {\scriptsize (0.045--0.061)} & {\scriptsize (0.032--0.060)} & {\scriptsize (0.029--0.042)} & {\scriptsize (0.018--0.043)} & {\scriptsize (0.215--0.445)} & {\scriptsize (0.18--0.42)} \\
Ministral-3-8B & prose & 0.134 & 0.036 & 0.029 & 0.023 & 0.025 & 0.021 & 0.120 & 0.22 \\
 & & & {\scriptsize (0.031--0.041)} & {\scriptsize (0.025--0.034)} & {\scriptsize (0.019--0.028)} & {\scriptsize (0.020--0.030)} & {\scriptsize (0.016--0.026)} & {\scriptsize (0.030--0.220)} & {\scriptsize (0.16--0.28)} \\
 & code & 0.181 & 0.061 & 0.041 & 0.029 & 0.031 & 0.019 & 0.345 & -- \\
 & & & {\scriptsize (0.052--0.071)} & {\scriptsize (0.034--0.048)} & {\scriptsize (0.025--0.034)} & {\scriptsize (0.025--0.036)} & {\scriptsize (0.013--0.028)} & {\scriptsize (0.215--0.480)} & \\
\bottomrule
\end{tabular}}
\end{table}

We registered three repetitions before their data, with the same masks, positions and analysis (Supplement~\ref{supp:prereg}): Gemma-3-4B on the same 48 prose and 48 code documents, with its five global layers limited; Gemma-3-1B on the next 48 documents of each domain; and Gemma-4-26B-A4B \citep{gemmateam2026gemma4}, a mixture-of-experts model, on the same documents in its own tokens, identical for 94 of the 96 documents (Table~\ref{tab:octaves2}).
In Gemma-3-4B all seven registered predictions held: on prose the octave gain fell from 0.041 at $[1{,}024, 2{,}048)$ to 0.025 at $[4{,}096, 8{,}192)$ (difference 0.017, 95\% interval 0.012--0.021) and then stayed level; a single power law fitted prose poorly ($\chi^2 = 17.2$ on 3 degrees of freedom); the range beyond 16{,}384 tokens gained more per unit of $\ln \ell$ than $[8{,}192, 16{,}384)$ (0.062 against 0.035 on prose, 0.067 against 0.045 on code); the first 1{,}024 tokens supplied 0.34 (0.26--0.41) of that range's prose gain; and code gained more than prose (0.185 against 0.142 nats per token at $W = 1{,}024$; difference interval 0.011--0.075).
On the next 48 documents of each domain, Gemma-3-1B repeated its exponents ($\gamma = 0.165$, 0.090--0.250, on prose and 0.395, 0.275--0.510, on code, both inside the intervals of the first 48) and the denser range beyond 16{,}384 tokens, but not its start share: the first 1{,}024 tokens supplied 0.341 of the prose gain from beyond 16{,}384 tokens, below the registered interval 0.388--0.529 from the first 48, so that prediction failed.
On these documents a single power law fitted prose acceptably ($\chi^2 = 4.61$ on 3 degrees of freedom, against 22.3 on the first 48) and code poorly (12.96).
In Gemma-4-26B-A4B, six of the seven registered predictions held, and so did a validity control: where a window of 16{,}384 tokens equals full attention, the two masks changed the loss by $-0.00002$ nats per token on prose and $+0.00004$ on code.
On prose its octave gains fell from 0.028 to 0.021 and then stayed level, nearly flat ($\gamma = 0.050$, $-0.040$--0.140); a single power law fitted them poorly ($\chi^2 = 14.9$); the range beyond 16{,}384 tokens was denser per unit of $\ln \ell$; and the first 1{,}024 tokens supplied 0.34 (0.28--0.41) of its prose gain.
Code did not gain more than prose (0.121 against 0.116 nats per token at $W = 1{,}024$; difference interval $-0.023$--0.033), so that prediction failed.
Its first smoke test failed on exact-equality checks, because in bf16 its expert products depend on the routing of every token in the batch.
Before any run data, we replaced those checks by the tolerance rule of our other measurements and added the validity control above; the smoke test's values on two documents had been seen, and the control's tolerance was set after its smoke values were seen.

\begin{table}[t]
\centering
\caption{As Table~\ref{tab:octaves}, for the three registered repetitions: Gemma-3-4B on the same documents, Gemma-3-1B on the next 48 documents per domain, and Gemma-4-26B-A4B on the same documents in its own tokens. The start share is measured in both domains here.}
\label{tab:octaves2}
\setlength{\tabcolsep}{3pt}
\resizebox{\linewidth}{!}{%
\begin{tabular}{lllccccccc}
\toprule
Model & Domain & $G$ & $[2^{10}, 2^{11})$ & $[2^{11}, 2^{12})$ & $[2^{12}, 2^{13})$ & $[2^{13}, 2^{14})$ & $\ge 2^{14}$ & $\gamma$ & Start \\
\midrule
Gemma-3-4B & prose & 0.142 & 0.041 & 0.031 & 0.025 & 0.024 & 0.021 & 0.210 & 0.34 \\
 & & & {\scriptsize (0.036--0.047)} & {\scriptsize (0.027--0.036)} & {\scriptsize (0.021--0.030)} & {\scriptsize (0.019--0.029)} & {\scriptsize (0.015--0.027)} & {\scriptsize (0.115--0.310)} & {\scriptsize (0.26--0.41)} \\
 & code & 0.185 & 0.058 & 0.042 & 0.032 & 0.031 & 0.022 & 0.295 & 0.17 \\
 & & & {\scriptsize (0.049--0.068)} & {\scriptsize (0.036--0.049)} & {\scriptsize (0.026--0.038)} & {\scriptsize (0.026--0.038)} & {\scriptsize (0.014--0.035)} & {\scriptsize (0.160--0.420)} & {\scriptsize (0.11--0.27)} \\
Gemma-3-1B (new) & prose & 0.170 & 0.049 & 0.039 & 0.033 & 0.032 & 0.018 & 0.165 & 0.34 \\
 & & & {\scriptsize (0.042--0.056)} & {\scriptsize (0.033--0.046)} & {\scriptsize (0.027--0.040)} & {\scriptsize (0.025--0.038)} & {\scriptsize (0.014--0.023)} & {\scriptsize (0.090--0.250)} & {\scriptsize (0.27--0.43)} \\
 & code & 0.252 & 0.094 & 0.062 & 0.044 & 0.033 & 0.020 & 0.395 & 0.44 \\
 & & & {\scriptsize (0.077--0.113)} & {\scriptsize (0.049--0.079)} & {\scriptsize (0.037--0.052)} & {\scriptsize (0.027--0.038)} & {\scriptsize (0.016--0.024)} & {\scriptsize (0.275--0.510)} & {\scriptsize (0.37--0.52)} \\
Gemma-4-26B-A4B & prose & 0.116 & 0.028 & 0.024 & 0.021 & 0.022 & 0.020 & 0.050 & 0.34 \\
 & & & {\scriptsize (0.024--0.033)} & {\scriptsize (0.020--0.029)} & {\scriptsize (0.017--0.026)} & {\scriptsize (0.018--0.027)} & {\scriptsize (0.015--0.025)} & {\scriptsize ($-$0.040--0.140)} & {\scriptsize (0.28--0.41)} \\
 & code & 0.121 & 0.037 & 0.026 & 0.020 & 0.022 & 0.016 & 0.235 & 0.19 \\
 & & & {\scriptsize (0.029--0.046)} & {\scriptsize (0.022--0.032)} & {\scriptsize (0.016--0.024)} & {\scriptsize (0.017--0.028)} & {\scriptsize (0.010--0.026)} & {\scriptsize (0.025--0.425)} & {\scriptsize (0.12--0.30)} \\
\bottomrule
\end{tabular}}
\end{table}

\paragraph{Exact recall across Gemma-3 sizes.}
On the same 64 prose and 32 code test documents of 16{,}384 tokens, our exact index recovers 12\%, 7\%, 5\% and 5\% of the far-context gain of Gemma-3-1B, -4B, -12B and -27B on prose, and 33\%, 22\%, 18\% and 17\% on code. The share falls with size. From 12B to 27B the share changes by less than our intervals resolve.
Verbatim recall stays a minority of the far-context gain from 1B to 27B parameters.
The occupancy law predicts the share that a hashed index keeps within 1.5\% of the exact index's share in all four models; the 27B's prose cell is not evaluated, because its share is below the rule's floor of 5\%.
With 4{,}096 slots per order, the index and the tokens take 0.022\% (4B), 0.0070\% (12B) and 0.0056\% (27B) of the bits of the far KV cache.
These are the first 64 prose and 32 code test documents of Section~\ref{sec:exact} (its first 128 prose and 64 code documents, split the same way, with the mixture refitted on their calibration half); on them Gemma-3-1B's exact index recovers 11.6\% (prose) and 32.7\% (code) of its far-context gain, against 11.9\% and 37.7\% on all the test documents of Section~\ref{sec:exact}, whose numbers the paper keeps.
Gemma-3-1B has a local window of 512 tokens and the larger models one of 1{,}024; limiting the global layers to 1{,}024 tokens removes the same far context from each, but their local layers reach differently.

\section{Where the far-context gain lives and how to search for it: further results}
\label{app:search}

\paragraph{A sparse set of far keys carries the far gain.}
We then registered a test of where the rest of the far-context gain lives (Supplement~\ref{supp:prereg}).
On all 256 prose and 142 code documents of 16{,}384 tokens, an oracle gave the windowed model ($W = 1{,}024$), in every global layer and for every head and query, the $k$ far keys with the largest attention logits of the same forward pass, for $k$ from 8 to 512.
A few far tokens carry the far gain: giving each global head the 128 far keys it would weight most recovers 96\% (prose) and 99\% (code) of what Gemma-3-1B gains from beyond 1{,}024 tokens, and 94\% and 98\% where the exact index has no right token.
With 8 far keys per head, the oracle still recovers 66\% (prose) and 85\% (code) of the gain.
We registered the same test for Gemma-3-12B and Gemma-3-27B \citep{gemmateam2025gemma3} (Supplement~\ref{supp:prereg}).
The sparsity holds at scale: in Gemma-3-12B and -27B at 16K tokens, the 128 far keys per global head that the oracle ranks highest recover 88\% and 97\% (12B) and 96\% and 99\% (27B) of the far-context gain on prose and code, against 96\% and 99\% at 1B on the same documents.
Where the exact index has no right token, they recover 86\% and 95\% (12B) and 95\% and 98\% (27B).
The 8-key share is not monotone in size: at 12B, the 8 best far keys per head recover 41\% of the prose gain, against 66\% at 1B and 59\% at 27B; our registered prediction that they recover at least half failed at 12B.
We registered the same test for a second family, Ministral-3-3B and Ministral-3-14B \citep{liu2026ministral}, at 16{,}384 tokens (Appendix~\ref{app:prereg}).
The 128 far keys per head that the oracle ranks highest recover 82\% (prose) and 96\% (code) of the far-context gain in Ministral-3-3B, and 89\% and 97\% in Ministral-3-14B.
By our registered rule, Ministral-3-14B is sparse, while Ministral-3-3B is mixed on prose: where the exact index has no right token, its 128 keys recover 77\% of the prose gain, below the 80\% bar.
Two predictions failed: the 8 best far keys recover 42\% of Ministral-3-3B's prose gain, not half, and in both models the 128 keys hold only 49--56\% of the far attention weight, not 60\%.
The selection remains an oracle. These results cover three Gemma-3 sizes on the first 128 prose and 64 code documents of the test above, and two Ministral-3 sizes on documents of their own (Appendix~\ref{app:protocol}).
It was known that a few tokens carry most of the attention weight and that a top-$k$ oracle keeps dense attention's task accuracy \citep{zhang2023h2o,gupta2021topk,gao2026nearoracle,wang2026oracleprefill}, though not on every task \citep{chen2024magicpig}, and training-free sparse attention has been measured across model families and sizes, where larger sparse models beat smaller dense ones at equal cost \citep{nawrot2025sparse}.
What this test adds is the share of the far-context gain in loss that the oracle carries, also at the positions where the exact index has no right token.

\paragraph{Searching for those keys.}
We then registered a test of whether a cheap search finds those keys (Supplement~\ref{supp:prereg}).
On the same documents of Gemma-3-1B, each of five candidate generators gave every global head at most 128 far keys per query: pages of 16 consecutive keys ranked by an upper bound on their scores, as in Quest \citep{tang2024quest}; locality-sensitive hashing \citep{indyk1998approximate} of queries and keys \citep{kitaev2020reformer,chen2024magicpig} with random sign bits, a rounding-based similarity estimate \citep{charikar2002similarity}; product quantization of the keys \citep{jegou2011product,zhang2024pqcache} with an exact rerank of the 256 best approximate scores; the keys around the exact index's candidates; and those keys with the 6 best pages added (Appendix~\ref{app:protocol}).
We compare each generator's share with the oracle's share at the same budget, and count its cost as its key-scoring work per query, in units of one exact score, as a fraction of the far keys, averaged over queries; the oracle scores every far key, so its cost is 1.
In Gemma-3-1B at 16{,}384 tokens, no search of this registered test with a budget of 128 far keys per head recovers three quarters of the oracle's share at 15\% of its scoring cost.
The inverted-file index of the test below recovers, on that test's documents, 96\% (prose) and 98\% (code) of the oracle's share at this length. Its key-scoring work averages 16\% and 17\% of the oracle's per query and 6\% of the oracle's total over all queries, not counting its lookup tables, which would add about 17\% per query and 3\% of the total.
The problem is known: choosing a top-$k$ set by scoring keeps the selector's cost linear in the context \citep{yao2026retopk}, and approximate nearest-neighbour and maximum-inner-product indexes over the keys avoid scoring every key exactly (Section~\ref{sec:related}); we test such indexes below.
Page search recovers 40\% (prose) and 52\% (code) of the oracle's share at a cost of 0.126, and hashing 51\% and 58\% at 0.19 and 0.18; with a budget of 512 keys, page search recovers 70\% and 82\% of the 512-key oracle's share at the same cost.
Product quantization recovers at least 99\% of the oracle's share, also where the exact index has no right token, but at a cost of 0.21 without its lookup tables, which would add about 0.17; its approximate scores touch every far key, so its work per query still grows linearly with the context.
In Gemma-3-1B the verified index adds the verbatim keys that page search misses, at no scoring cost: the index's candidates with the 6 best pages recover 11 points more of the oracle's share than the 8 best pages on code, and 4 points more on prose.
Where the exact index has no right token, though, the index's candidates with the 6 best pages recover 19\% and 23\% of the gain there, against 31\% and 38\% for the 8 best pages.
At those positions the index's candidates alone make the loss worse than the windowed model's (a share of $-0.12$ and $-0.20$).
Controls that score no far key (the nearest far keys, the first ones or random ones) recover at most 14\% of the gain.

We registered the same test for Ministral-3-8B-Base at 16{,}384 tokens, with all 34 of its layers restricted (Supplement~\ref{supp:prereg}).
It ran page search, the index's candidates and their union on 61 prose and 32 code documents, with the nearest far keys as the control (Appendix~\ref{app:protocol}).
Ministral-3-8B-Base's far gain is sparse too: 128 far keys per head and layer recover 86\% (prose) and 97\% (code) of it.
On Ministral-3-8B-Base at 16K tokens, cheap searches recover part of the oracle's share: the best, page search, reaches 77\% (prose) and 81\% (code) at a cost of 0.126.
There the pages hold only 15\% and 16\% of the oracle's 128 keys, yet recover 77\% and 81\% of its share.
The index's candidates with the 6 best pages recover less than the 8 best pages (74\% and 80\% of the oracle's share), so the gain of the union in Gemma-3-1B did not carry over.
In an exploratory comparison, page search recovers far more of the oracle's share in Ministral-3-8B-Base than in Gemma-3-1B at the same cost; the models, their head dimensions and the restricted layers differ.

In our first registered test of cheap searches, at 16K tokens, with 128 far keys per head and key-scoring work averaging at most 15\% of the oracle's per query, the best search recovered 44\% (prose) and 63\% (code) of the oracle's share in Gemma-3-1B and 77\% and 81\% in Ministral-3-8B-Base.
Product quantization, which recovered at least 99\% in Gemma-3-1B, still scores every far key approximately; an inverted-file index that scores only the keys in the cells it probes recovered 92--98\% of the oracle's share at 16K and 32K tokens.
In Gemma-3-12B beyond 32K tokens, a fixed budget of 128 far keys per head holds a falling share of the far gain on long prose, but in a registered rerun with a budget growing as the square root of the length, the oracle's share stayed at 82--95\% from 32K to 128K tokens, and IVF-PQ recovered at least 99\% of that share with key-scoring work per query growing about as $N^{0.49}$.

We then registered a test of three sub-linear searches over the far keys of Gemma-3-1B at 16{,}384, 32{,}768 and 65{,}024 tokens: an inverted-file index of the keys with product-quantized scores and an exact rerank (IVF-PQ) \citep{jegou2011product}, as in vector-search libraries \citep{douze2024faiss}; a nearest-neighbour graph over the keys, as in graph indexes for approximate nearest-neighbour search \citep{malkov2016hnsw}; and an inverted-file index whose clusters grow online (Supplement~\ref{supp:prereg} and Appendix~\ref{app:protocol}).
Indexes of these kinds already serve long-context inference. Nearest-neighbour indexes over the cached keys adapt their search to the queries, because off-the-shelf indexes suffer from the mismatch between query and key distributions \citep{liu2024retrievalattention}; an attention-aware vector index clusters the cache in segments \citep{chen2025retroinfer}; separate partitions for queries and keys overcome the poor results of standard $k$-means partitioning \citep{mazare2025saap}; an inverted-file index over the keys of a learned indexer keeps new keys searchable during prefill \citep{park2026attentionindex}; an inverted-file index with product quantization over the cached keys ranks every indexed token by its approximate score \citep{shao2026pqhsa}; and vector quantization of the keys retrieves the top-$k$ tokens \citep{he2025a2ats}. Hashing of queries and keys \citep{guo2026dashkv}, online clustering of the cache \citep{hu2025centroidkv} and the reuse of retrieved keys across similar queries \citep{yi2025litecache} reduce the cost of long-context inference.
Attention in pretrained models has also been accelerated without retraining \citep{mao2024iceformer} and approximated in sub-quadratic time with guarantees \citep{han2023hyperattention,zandieh2023kdeformer,zandieh2024subgen}.
What this test adds is the share of the far-context gain that such searches recover in a pretrained model as the context grows.
In Gemma-3-1B, no sub-linear search we tried keeps three quarters of the oracle's share on prose at all three lengths we tested, 16K, 32K and 64K tokens.
Of the three, IVF-PQ recovers the most at 16K and 32K tokens: 96\% and 92\% of the oracle's share on prose, and 98\% and 96\% on code.
On code it keeps 91\% at 64K, and its key-scoring work per query in the last quarter of each document grows about as $N^{0.31}$ on prose and $N^{0.32}$ on code from 16K to 64K tokens, not counting its lookup tables.
On prose at 64K it recovers 30\% of the oracle's share.
Our 64K length (65{,}024 tokens) lies beyond Gemma-3-1B's maximum context length of 32{,}768 tokens: there the oracle itself recovers only 48\% of the prose far gain (90\% on code), and 128 random far keys per head raise the loss above the windowed model's.
The online index, the better of the other two, recovers 56\% (prose) and 58\% (code) of the oracle's share at 16K.
In an exploratory reading, at 32K tokens IVF-PQ's key-scoring work per query averages 11\% of the oracle's, not counting its lookup tables, which would add about 9\%, and it recovers 92\% (prose) and 96\% (code) of the oracle's share; the registered test, which also required 64K, failed.

We repeated the test in Gemma-3-12B, whose context covers 128K tokens (Supplement~\ref{supp:prereg} and Appendix~\ref{app:protocol}).
The registered test could not be decided: beyond 32K tokens, the 128 highest-scoring far keys per head held only 73\% (64K) and 66\% (128K) of the far gain on prose, below the 80\% floor that we had registered for a valid length (91\% and 88\% on code).
Because our validity floor kept the Gemma-3-1B test's budget of 128 far keys per head, it could not tell a length beyond the model's context from a budget too small for a longer context.
A second registered test, on 8 prose and 15 code documents (the first test in Gemma-3-12B used 7 and 11 of them), let the budget grow with the length, and all of its predictions held (Supplement~\ref{supp:prereg} and Appendix~\ref{app:protocol}).
With $128\,(N/32\text{K})^{1/2}$ far keys per head (181 at 64K and 256 at 128K tokens), the oracle recovered 82\% of the far gain on prose at both lengths (83\% at 32K) and 94\% and 93\% on code (95\% at 32K).
A budget of about $\sqrt{N}$ keys per query is not new: trained sparse attention with fixed \citep{child2019sparse} or routed \citep{roy2021routing} patterns reads about that many, for a total of $O(N\sqrt{N})$ over $N$ queries, and $k$NN attention has been analysed with about $\sqrt{N}$ nearest keys per query \citep{haris2025knn}.
The square root of the length is also, up to a constant, the number of keys that a single black-box maximum-inner-product index must retrieve for an attention estimate of fixed accuracy, unless the keys and queries are augmented \citep{zharkov2026blackbox}.
A sampling estimator, by contrast, reads a number of values that does not grow with the length, although its candidate scan reads every key \citep{li2026perturbed}.
IVF-PQ recovered at least 99\% of the oracle's share at every length, while its key-scoring work per query in the last quarter of each document grew about as $N^{0.49}$ from 32K to 128K tokens, not counting its lookup tables.
A budget proportional to the length (512 keys at 128K), a fixed fraction of the keys as in \citet{nawrot2025sparse}, raised the oracle's share to 90\% (prose) and 96\% (code) at 128K, but IVF-PQ's key-scoring work then grew about as $N^{0.90}$.

We registered the same test for a smaller model of the family, Gemma-3-4B, on the 8 prose documents above and the first 16 code documents (Supplement~\ref{supp:prereg} and Appendix~\ref{app:protocol}); every verdict matched Gemma-3-12B's.
With $128\,(N/32\text{K})^{1/2}$ far keys per head, the oracle recovered 83\% of the far gain on prose at 128K tokens, against 85\% at 32K, and 94\% against 95\% on code.
IVF-PQ recovered at least 98.6\% of the oracle's share at every length, while its key-scoring work per query in the last quarter of each document grew about as $N^{0.49}$ from 32K to 128K tokens, not counting its lookup tables.

We registered the same test for a second family, Ministral-3-8B-Base and Ministral-3-3B-Base \citep{liu2026ministral}, and ran it at 32K and 64K tokens; every verdict matched Gemma-3-12B's (Supplement~\ref{supp:prereg} and Appendix~\ref{app:protocol}).
In the configurations we loaded, both use full attention in every layer, so we restricted all of their layers.
We used the same 8 prose documents and 8 of the 15 code documents, re-encoded with their tokenizer.
With $128\,(N/32\text{K})^{1/2}$ far keys per head, the oracle's share at 64K stayed within 2 points of its 32K level in both models and domains.
In a later registered test on 6 prose and 6 code documents of this test, Ministral-3-3B held its 32K share at 128K tokens with the same budget (74\% against 75\% on prose, 93\% against 93\% on code), and IVF-PQ kept 94\% of the oracle's share on prose at 128K (Supplement~\ref{supp:prereg}).
At 64K the oracle recovered 82\% of the far gain on prose and 95\% on code in Ministral-3-8B, and 76\% and 94\% in Ministral-3-3B.
IVF-PQ recovered at least 97.9\% of the oracle's share at both lengths, while its key-scoring work per query in the last quarter of each document grew about as $N^{0.45}$ to $N^{0.47}$ from 32K to 64K tokens, not counting its lookup tables.
With a budget proportional to the length, IVF-PQ's key-scoring work grew about as $N^{0.92}$ to $N^{0.93}$.
We had also predicted that Ministral-3-8B would keep its 32K share with a more slowly growing budget than Gemma-3-12B; this secondary prediction failed on prose and held on code only by its point estimate.

A registered variant that kept 128 exact far keys per head and stood in for the unread keys of each probed IVF cell with one summary of their mean score and value, as in multipole attention, PQ-HSA, clustered attention and OpenAttention \citep{hooper2025multipole,shao2026pqhsa,vyas2020clustered,yu2026openattention}, was KILLED by its registered rule: in Gemma-3-4B its share fell by more than our 5-point tolerance from 32K to 128K tokens (8.3 points on prose, 5.4 on code), although the summaries added 18 points of the prose far gain at 128K (Appendix~\ref{app:prereg}).
Every other blind prediction held; five predictions about Ministral-3-8B were not blind, because we wrote them after a pilot measurement of that model on overlapping documents (Supplement~\ref{supp:prereg}).

\paragraph{The spectrum of far attention.}
Attention is known to flatten as the context grows unless logits are rescaled \citep{nakanishi2025ssmax,velickovic2025softmax,chen2026critical,hayase2026critical}, and attention entropy has been measured against length \citep{hu2026length}; \citet{bruno2026scaling} show, for random keys on a sphere, when a finite set of the nearest keys keeps macroscopic mass.
We measure the R\'enyi spectrum per head at the orders $q = 1/2, 1, 2, \infty$ inside the trained context and test the budget it implies.
For each head we measure the R\'enyi entropies $H_q$ of its attention over the $n$ far keys (beyond the local window, without the first token, renormalized) at several context lengths; the least-squares slope of $H_q$ against $\ln n$ is the head's generalized dimension $D_q$ \citep{hentschel1983generalized,halsey1986fractal}, and its 80\% key budget is the smallest number of far keys that together hold 80\% of the far mass.
Budgets that keep a fixed share of the attention mass have been proposed \citep{lin2025twilight}, longer sequences are known to tolerate higher sparsity \citep{nawrot2025sparse}, and scale-invariant attention sparsity has been proposed as a design condition \citep{anson2025scaleinv}.
Far attention had generalized dimensions in 97.5\% (Gemma-3-4B) and 97.8\% (Ministral-3-3B) of heads, and the 80\% key budget grew with an exponent within $[D_1 - 0.2, D_1 + 0.15]$ in 97.5\% and 99.9\% of heads; but $D_1$ from the two shortest lengths did not extrapolate this budget to the longest length better than the budget's own two-point slope by our registered margin (mean absolute errors 0.320 against 0.339 and 0.476 against 0.501 in log units).
In the same models, $D_{1/2}$ exceeded $D_2$ by at least 0.1 in 86\% and 87\% of heads, and page-level $D_1$ was within 0.1 of key-level $D_1$ in 92.5\% and 93.0\% of heads.
Here a head is one global layer's query head in one domain.
On two models whose attention we had not examined before registering the test, Ministral-3-14B and the instruction-tuned Gemma-3-270M, the same measurement replicated every result: far attention had generalized dimensions in 99.2\% and 95.8\% of heads, the 80\% key budget followed $D_1$ in 97.3\% and 100\%, $D_{1/2}$ exceeded $D_2$ by at least 0.1 in 88.7\% and 75.0\%, page-level $D_1$ stayed within 0.1 of key-level $D_1$ in 84.8\% and 87.5\%, and $D_1$ again failed to forecast the budget better than the budget's own slope by our margin (0.022 and $-0.005$ log units).
Our prior probabilities for the replication were written after we had seen the first two models' probe, one prose and one code document each, and before their main results.
Before the replication, the re-use measurement of Appendix~\ref{app:against} had used the first 16{,}384 tokens of 4 of its documents with Gemma-3-270M-it.
Gemma-3-270M-it has only 24 such heads (3 global layers, 4 heads, 2 domains), so its fractions move in steps of 1/24.

\section{Key-value recall across architectures}
\label{app:kv}

\subsection{Exact recall across architectures}
\label{sec:c5}

\paragraph{Task.}
Each prompt holds $K$ lines ``\emph{key}: \emph{value}'' at fixed relative positions in FineWeb-Edu text, cut so that the context has $N$ tokens in the model's own tokenizer.
Keys are pairs of words that never occur in the surrounding text; values are uniform six-digit strings, so $V = 10^6$.
The grid has $N \in \{1\mathrm{K}, 4\mathrm{K}, 16\mathrm{K}, 64\mathrm{K}\}$ and $K \in \{4, 16, 64, 256, 1{,}024\}$ with $12K \le N/2$, 16 prompts per cell.
A distance sweep for Mistral-7B and Mamba-Codestral stores one pair, then $d$ tokens of text, then its query, for $d$ from 1{,}024 to 61{,}440 tokens.

\paragraph{Models.}
Ministral-3-8B-Base \citep{liu2026ministral} uses full attention in every layer; gemma-3-4b-pt and gemma-3-12b-pt \citep{gemmateam2025gemma3} have 5 of 34 and 8 of 48 layers with global attention and local attention elsewhere; Mistral-7B-v0.1 \citep{jiang2023mistral} attends to a sliding window of 4{,}096 tokens in all 32 layers; Nemotron-3.5-Lightning-30B-A3B-Base \citep{nvidia2026nemotron35} is a hybrid of 23 Mamba-2 layers and 6 attention layers; and Mamba-Codestral-7B-v0.1 has only Mamba-2 layers \citep{dao2024ssd}.

\begin{table}[t]
\caption{Exact recall of key-value pairs (fraction of queried values; range over the numbers of stored pairs $K$ tested at each context length $N$), state bits after a context of 64K tokens, and the largest recovered information over the grid divided by the state bits at that cell (Appendix~\ref{app:protocol} gives the state bits at every length).
fail$^\dagger$: every prompt in these cells had more than $2^{16} = 65{,}536$ tokens, and our software stack failed for the models with sliding-window layers (text); the cells do not measure the models.
$^\ast$At 16K tokens.
The index's state is given for Ministral-3-8B's tokens.
G: $10^9$ bits; M: $10^6$ bits; n/t: not tested.
In the grid, gemma-3-12b was tested only at 64K tokens, where our software stack failed; it is not shown.}
\label{tab:c5}
\centering
\footnotesize
\setlength{\tabcolsep}{3.2pt}
\begin{tabular}{llccccrc}
\toprule
& & \multicolumn{4}{c}{exact recall at $N$ tokens} & state & recovered bits \\
\cmidrule(lr){3-6}
model & sequence mixer & 1K & 4K & 16K & 64K & bits & per state bit \\
\midrule
Ministral-3-8B & full attention & 0.98--1.00 & 1.00 & 0.97--1.00 & 0.92--1.00 & 73.0 G & $2.8\times10^{-7}$ \\
gemma-3-4b & local-global & 0.98--1.00 & 0.95--1.00 & 0.95--0.98 & fail$^\dagger$ & 11.7 G & $1.4\times10^{-6}$ \\
Mistral-7B & sliding window & 1.00 & 0.96--1.00 & 0.14--0.27 & fail$^\dagger$ & 4.29 G & $2.9\times10^{-7}$ \\
Nemotron-3.5 & hybrid & 0.98 & 0.78--0.86 & 0.36--0.73 & n/t & 1.20 G$^\ast$ & $3.0\times10^{-6}$ \\
Mamba-Codestral & Mamba-2 & 0.98--1.00 & 0.86--0.97 & 0.25--0.80 & 0.00--0.17 & 2.19 G & $1.8\times10^{-6}$ \\
\midrule
pointer index & verified, exact & 1.00 & 1.00 & 1.00 & 1.00 & 10.6 M & $1.9\times10^{-3}$ \\
\bottomrule
\end{tabular}
\end{table}

\begin{figure}[t]
\centering
\includegraphics[width=\linewidth]{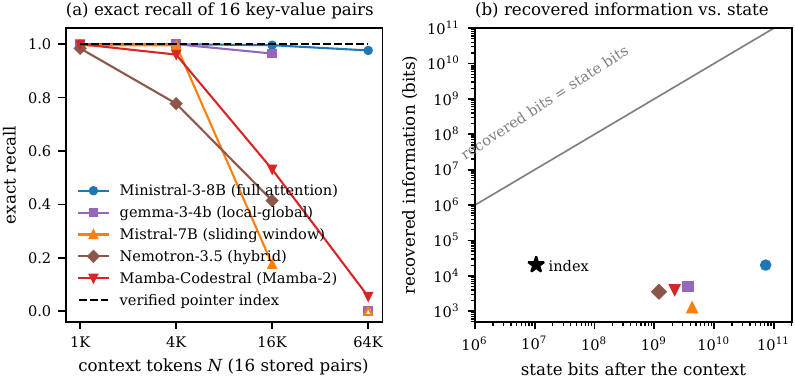}
\caption{Key-value recall in pretrained models.
(a) Exact recall of 16 stored pairs against context length (gemma-3-12b was not tested with 16 pairs); open markers: the 64K cells of the models with sliding-window layers, where our software stack failed.
(b) The largest recovered information of each model over the grid against its state bits at that cell (markers as in a; gemma-3-12b recovered no positive information in its cells); the line marks one recovered bit per state bit; the star is the verified pointer index at 64K tokens.}
\label{fig:frontier}
\end{figure}

\paragraph{Results.}
Every neural model tested at 1{,}024 tokens recalls 98--100\% of the queried values there (Table~\ref{tab:c5}; Figure~\ref{fig:frontier}a).
Full attention keeps this up to 64K tokens and 1{,}024 pairs (92--100\%), with 73.0 Gbit of cache at 64K tokens.
The verified pointer index recalls every queried value, in every cell and for every model's tokens (Appendix~\ref{app:protocol} describes this arm).
At 64K tokens, nine orders of one 16-bit pointer per position and Ministral-3-8B's tokens at 17 bits take 10{,}551{,}457 bits; Ministral-3-8B's cache takes 73{,}015{,}558{,}144 bits, more than 6{,}900 times as many.
Mistral-7B recalls 14--27\% at 16K tokens, and with a single stored pair it recalls every value at a distance of 3{,}584 tokens and none at 4{,}608 tokens or more: a step at its window.
The Nemotron hybrid keeps a fifteenth of the state of full attention at 16K tokens and recalls 36--73\% there.
Mamba-Codestral's fixed state of 2.19 Gbit recalls 25--80\% of the values at 16K tokens and 0--17\% at 64K tokens.

\paragraph{Partial recall.}
Exact match misses what a fixed state still knows.
At 64K tokens, Mamba-Codestral's recovered information grows from 1{,}094 nats with 256 pairs to 2{,}796 nats with 1{,}024 pairs, 2.73 nats per pair out of $\ln 10^6 \approx 13.8$, although it recalls 3\% and 0\% of these values exactly.
We had predicted that its information would saturate, at most 1.25 times higher with 1{,}024 pairs than with 256; the ratio is 2.56.

\paragraph{Recall per state bit.}
Full attention recovers $2.8\times10^{-7}$ bits of information about the stored values per bit of state, the other neural models $2.9\times10^{-7}$ to $3.0\times10^{-6}$, and the index $1.9\times10^{-3}$ (Table~\ref{tab:c5}; Figure~\ref{fig:frontier}b).
These ratios are small for every model because the task holds at most $1{,}024 \log_2 10^6 \approx 20{,}410$ bits; they compare architectures on one task, not capacities.
Capacities have been estimated at about one real number of input history per hidden unit of a trained recurrent network \citep{collins2017capacity} and a few bits per parameter of a language model \citep{allenzhu2024capacity,morris2025memorize}.
The index's advantage is specific to verbatim cues: it recalls a value only if the query repeats the key exactly, which this task guarantees and natural text often does not (Section~\ref{sec:share}).

\paragraph{The 2$^{16}$-token boundary of our software stack.}
The two gemma-3 models and Mistral-7B recalled nothing at 64K tokens, even pairs written fewer than 4{,}000 tokens before the query.
In exploratory runs with gemma-3-4b, the failure began near $2^{16} = 65{,}536$ tokens per prompt (Appendix~\ref{app:protocol}).
Ministral-3-8B, which has no sliding-window layers, did not fail.
We report this as an observation about our software stack, transformers 5.23 with PyTorch's scaled dot-product attention and sliding-window masks, not about the models.
The registered predictions that these cells tested are counted as failed (Supplement~\ref{supp:prereg}).

\paragraph{Forgetting in a fixed state.}
We registered a controlled test of how Mamba-Codestral forgets (Supplement~\ref{supp:prereg}): a target pair, then text that holds $m$ later pairs or none, then the target's query at a lag of about 4K, 8K or 16K tokens, with or without 16 earlier pairs before the target; a second arm queried pairs from the first, middle and last tenths of a list of 256 pairs.
At lags up to 16K tokens, a 7B Mamba-2 forgets by interference rather than by elapsed text: at the same lag of 7{,}898 tokens a lone pair is recalled 96\% of the time, but 54\% after 64 competing pairs (at 15{,}898 tokens: 100\% against 19\%).
It also recalls the first pairs of a long list better than the middle ones (33\% against 19\%), and the last ones as often as the first.
Mamba language models of 1.4B and 7B parameters show this U-shaped profile on structured recall \citep{airlangga2025mamba}, and language models often show it in key-value retrieval and question answering over long contexts \citep{liu2023lost} and in other tasks \citep{guo2024serial}; it can emerge from the retrieval demands of training \citep{salvatore2025lost}.
In an exploratory comparison that we had not registered, pairs stored before the target interfere as well: with 16 earlier pairs and none after it, the target is recalled 65\%, 42\% and 19\% of the time at the three lags, against 98\%, 96\% and 100\% for a lone pair.
The registered prediction that, within 4{,}096 tokens, pairs followed by 64 later pairs are recalled at least 30 points less often than pairs followed by at most 3 failed: both groups were recalled 62.5\% of the time, and every pair of the second group followed 16 earlier pairs.
Beyond the lags of this test, elapsed text alone erases a lone pair: in the distance sweep its recall falls from 92\% at 16K tokens to 8\% at 48K (Section~\ref{sec:against}).

\section{How pretrained models forget}
\label{app:against}

\subsection{How pretrained models forget}
\label{sec:against}

\paragraph{The measurements obey the bounds.}
In all six models of Section~\ref{sec:c5} and in every cell, the summed recovered information of each prompt's queries stayed below $\ln M$, a check we registered to detect errors in our scoring or state accounting (Theorem~\ref{thm:logloss} bounds its average over values).
The bound is far from binding here: the task holds at most about 20{,}410 bits, and every state held at least $4 \times 10^8$ bits.

\begin{figure}[t]
\centering
\includegraphics[width=\linewidth]{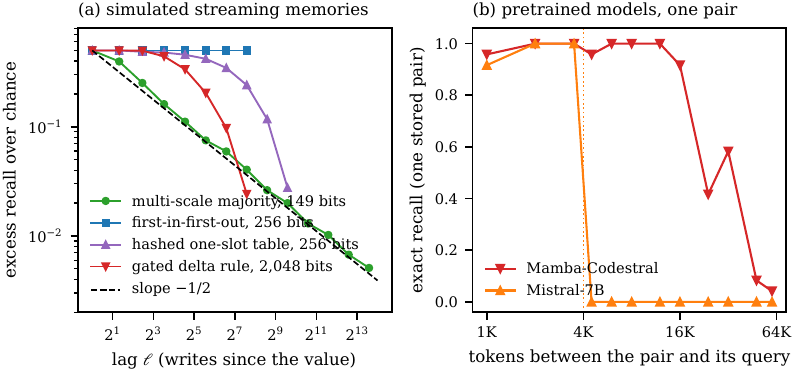}
\caption{Forgetting curves.
(a) Simulated streaming memories on random bits: excess recall over chance against the lag, for lags where it exceeds three standard errors; the dashed line has slope $-1/2$.
(b) Exact recall of one stored pair against the number of tokens between the pair and its query, in two pretrained models; the dotted line marks Mistral-7B's window of 4{,}096 tokens.}
\label{fig:forgetting}
\end{figure}

\paragraph{Forgetting curves.}
We measured forgetting in streams of 2{,}048 lines ``\emph{key}: \emph{value}'' with no other text, values of $D \in \{1, 3, 6\}$ digits, followed by 64 queries at log-spaced lags and one control, 48 prompts per $D$, in five of the models.
At these lengths the bounds of Section~\ref{sec:limits} do not bind.
The 2{,}048 six-digit values of a stream carry at most 40{,}820 bits, while every state we measured on these streams held more than $10^9$ bits, Mamba-Codestral's fixed state 2.19 Gbit.
Nor could any prompt of these lengths make them bind for these states (Appendix~\ref{app:protocol}).
The shapes of forgetting below are therefore properties of the models' update rules, not consequences of Theorem~\ref{thm:forgetting}.
No curve passed the registered test for critical forgetting, a straight segment in log-log coordinates with slope between $-0.62$ and $-0.38$ over a factor of 16 in lag.
With six-digit values, Ministral-3-8B recalled every queried value, and gemma-3-4b 98--100\% at every lag from 2 to 2{,}047 lines (65\% at lag 1): their caches hold the whole stream.
Mistral-7B recalled 99\% of the values written at most 2{,}048 tokens before the query and none of those written 8{,}192 tokens or more before: a step at its window.
Mamba-Codestral's recall was U-shaped in the lag: 76\% at lag 1, 8\% at lags of 256--511 lines and 21\% at lags of 1{,}024--2{,}047 lines, so the first pairs of the stream were recalled better than the middle ones, as in other Mamba language models \citep{airlangga2025mamba}.
We had predicted a cliff or an accelerating decay for it; the U shape failed that prediction, so the reading we had registered, that bounded pretrained memories forget by cliffs or accelerating decay and never at the critical rate, was not supported.
We had also registered that Mistral-7B and Mamba-Codestral forget in token time, that is, that their one-digit values are forgotten at most 3 times later than their six-digit values, counted in lines.
For Mistral-7B, one-digit values were forgotten 2.0 times later, and the prediction held; Mamba-Codestral's recall of one-digit values never fell below half of its largest value at the lags we measured, so its ratio is undefined and the prediction failed.
In the single-pair distance sweep of Section~\ref{sec:c5}, Mamba-Codestral forgets in a cliff: its recall falls from 92\% at 16K tokens to 8\% at 48K, a factor of 3 in distance, where we had allowed 8 (Figure~\ref{fig:forgetting}b).

\paragraph{How attention re-uses cached keys.}
Three registered predictions about how attention re-uses cached keys held in all six model-domain cells.
In Gemma-3 models with 270M, 1B and 4B parameters, on prose and on Python code at 16K tokens, the chance that the global layers attend again to a cached key (mean attention over query heads of at least 0.01 within the next 256 queries) fell as a power of the time since that key's last such use: its log-odds fell with slopes of $-0.99$ to $-1.13$ against the log of that time ($R^2$ 0.95--0.96, against 0.73--0.81 for an exponential, in registered least-squares fits over octaves of that time, each octave weighted by its number of observations).
It rose 2.1- to 3.2-fold from one to 33--64 past uses (counted 256 to 1{,}023 queries after the last use), and it was higher after massed than after spaced past uses at short lags (under 256 queries) but lower at long lags (1{,}024 or more).
In two more model lines, Ministral-3 (3B at 16K and 8B at 32K tokens) and Mistral-7B (at 16K tokens, with lags inside its 4{,}096-token window), the three regularities passed our registered test, which required each to hold in at least 4 of the 6 model-domain cells (Supplement~\ref{supp:prereg}).
In the four Ministral-3 cells, the log-odds of re-use fell with slopes of $-1.38$ to $-1.16$ against the log of the time since the last use.
In both Mistral-7B cells the slopes, $-1.81$ and $-1.56$, lay outside our registered range of $-1.5$ to $-0.5$, although the power law still fitted better than an exponential.
Re-use rose with the number of past uses in all six cells, and the reversal between massed and spaced past uses appeared in five, all but Mistral-7B on code.
Tokens that received attention are known to receive it again, also after gaps \citep{liu2023scissorhands,zhang2025lazyeviction}, and eviction scores already decay with the time since the last attention \citep{matam2026memdecay} or as a power of a key's age \citep{xiang2026nohaircache}.
The three regularities are those of the base-level equation of the ACT-R architecture, in which an item's usefulness depends on how often and how recently it was used, with a power-law decay \citep{lex2019hashtag}, and of an activation-based model of the spacing effect \citep{pavlik2005practice}; memory has been argued to reflect the environment \citep{anderson1991reflections}, and word recurrences in text are themselves bursty \citep{altmann2009beyond}.
As a retention rule, the power law did no better than a tuned exponential in our registered screen, whose verdict for that rule was NO GO (Supplement~\ref{supp:prereg}).

\begin{figure}[t]
\centering
\includegraphics[width=\linewidth]{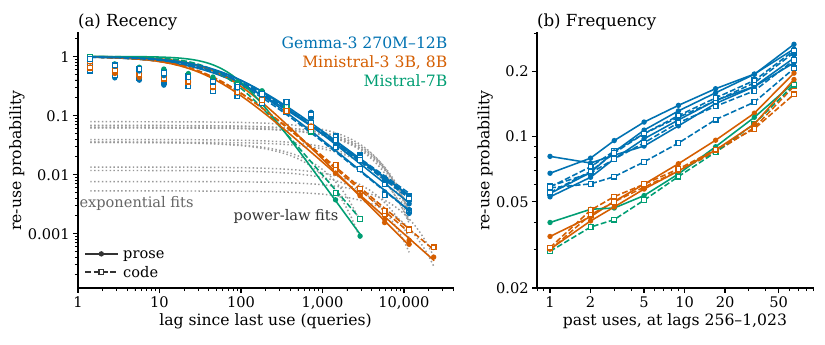}
\caption{Re-use of cached keys falls with the lag, closer to a power law than to an exponential, and is higher after many past uses than after one, in all 14 model-domain cells (12 documents each). (a) Probability that a key is attended again within 256 queries; coloured: power-law fits, grey: exponential fits, both weighting each octave bin of the lag by its number of observations. (b) The same, against the number of past uses, at lags 256--1{,}023.}
\label{fig:reuse}
\end{figure}

Figure~\ref{fig:reuse} shows the re-use curves of the 14 cells, including Gemma-3-12B and the other two families at 12 documents per cell.

\paragraph{Gemma-3-12B.}
We registered the same measurement for Gemma-3-12B \citep{gemmateam2025gemma3}, with 12 documents per domain: the power-law, frequency and spacing predictions held on prose and on code, with slopes of $-1.11$ and $-1.04$.
Re-use rose 3.5- and 3.3-fold from one to 33--64 past uses, and the power law fitted better than an exponential ($R^2$ 0.96 and 0.97 against 0.79 and 0.71).
A setup check ran this model on one prose and one code document before registration; without them, the slopes are $-1.10$ and $-1.04$, and every outcome is unchanged.

\paragraph{Twelve documents per cell in the other two families.}
With 12 documents per cell instead of 6, the power-law prediction again held in the four Ministral-3 cells, with slopes of $-1.17$ to $-1.38$.
In both Mistral-7B cells the slopes, $-1.90$ and $-1.61$, again lay outside the registered range, although the power law still fitted better than an exponential.
The frequency prediction held in all six cells (3.1- to 3.9-fold), and the spacing prediction now also held for Mistral-7B on code (0.144 after massed against 0.136 after spaced uses, under 256 queries).
Our prediction that the same cells would hold as with six documents failed through that cell; our prediction that every slope would move by less than 0.1 held (largest change 0.08).

\paragraph{Twenty-four documents per Gemma-3 cell.}
As a descriptive extra, we repeated the Gemma-3 measurement on 12 more documents per model and domain; the registered 12 still decide every verdict.
On the 12 new documents and on all 24, the power-law, frequency and spacing predictions held in all six cells; on the 24, the slopes were $-1.01$ to $-1.17$ ($R^2$ 0.95--0.97 against 0.75--0.81).
We had predicted that every slope would move by less than 0.1; on the new documents, Gemma-3-1B's prose slope moved by 0.100, from $-0.997$ to $-1.097$.
On all 24 documents the prediction held: the largest move was 0.05.
The screen read NO GO again on the 24 documents: the rule beat the best prior rule other than the exponential in three cells at each budget, all on code.
Our other predictions for the 24 documents held: the rule stayed within 0.02 of the tuned exponential in every cell, and on prose it never beat the power law of the key's age.
At 256 kept keys the rule exceeded cumulative attention by 0.033 to 0.110 and fell 0.097 to 0.260 short of the oracle, in every cell.
We scored the ten predictions for these runs locally with the scoring script of the first measurement, because the node's analysis job lacked it; on that measurement's records the script reproduces its registered scores exactly.
One originally selected document was replaced because a setup check had displayed its numbers.
Before this test, other projects in this work had measured the 1B model's loss on 13 of these documents; we had not read those records.
Three of the new prose documents had been used, at 32{,}768 tokens, in the screen's 4B test at 32K tokens.

\paragraph{Three more models.}
We registered the same measurement for three more models, with 12 documents per domain: the base models gemma-4-31B \citep{gemmateam2026gemma4} and Nemotron 3.5 Lightning 30B-A3B \citep{nvidia2026nemotron35}, and the post-trained Muse-Glimmer-30B \citep{abtahizadeh2026museglimmer}.
The power-law, frequency and spacing predictions held in all six cells, with slopes of $-1.04$ and $-1.06$ (gemma-4-31B), $-1.27$ and $-1.43$ (Nemotron) and $-1.02$ and $-1.03$ (Muse-Glimmer-30B).
Re-use rose 2.6- to 4.4-fold from one to 33--64 past uses, and the power law fitted better than an exponential in every cell ($R^2$ 0.96--0.98 against 0.69--0.80).
We had predicted shallower slopes, above $-1.0$, for Muse-Glimmer-30B, whose captured layers carry no positional encoding in the configuration we loaded; this failed narrowly, at $-1.02$ and $-1.03$.
All three models passed a check of the evaluation path on raw text, a next-token loss below 3 nats, so no cell was set aside.
We captured the layers that attend over the whole context in the configurations we loaded: gemma-4-31B's 10 full-attention layers, Nemotron's 6 attention layers and Muse-Glimmer-30B's 13 layers without positional encoding.

\paragraph{Equal weight per octave bin of the lag.}
With equal weight per octave bin of the lag, instead of weights by observations, the power law still fitted better than an exponential in all 14 cells ($R^2$ 0.87--0.96 against 0.60--0.75).
The slopes became shallower: $-0.64$ to $-0.78$ in Gemma-3, $-0.81$ to $-0.94$ in Ministral-3, and $-1.01$ and $-1.14$ in Mistral-7B.
The weighted fits follow the long lags, where most observations lie, so the points lie below them at lags of 2 to 63 queries and above them at 256 to 1{,}023 (Figure~\ref{fig:reuse}a).
\paragraph{Softmax dilution.}
Attention pays for retrieval from long contexts in another way, through softmax dilution; Supplement~\ref{app:softmax} gives its exact form and measures it in Gemma-3-1B.

\paragraph{The index against the law.}
Under Assumption~\ref{ass:uniform}, the verified index forgets in later distinct keys at the rate $(1-1/B)^F$ (Proposition~\ref{prop:survival}): exponentially, like the hashed table of Figure~\ref{fig:forgetting}a, and far from the critical rate.
It does not need to be critical, because it keeps the token history; its slots set how many distinct contexts it can still point to.
A memory that must recall facts written long ago without keeping the history, as the recurrent state of a language model must, is bound by Theorem~\ref{thm:forgetting} when the facts are uniformly random values; the pretrained models we measured hold far more state than our streams carry, so the bound did not constrain them.

\section{The value and allocation of recall, and simulated memories}
\label{app:value}

\paragraph{The value of recall to a task.}
A task may value recall at some lags more than at others.
\begin{assumption}[Linear value]
\label{ass:value}
A task gains $w_\ell \ge 0$ per unit of excess recall $r_\ell - 1/V$ at lag $\ell$, so the value of a memory to the task is $\sum_\ell w_\ell (r_\ell - 1/V)$.
\end{assumption}
Theorem~\ref{thm:forgetting} bounds the squared excess recall summed over lags, as the classical bounds on the memory of linear networks do for their measures of memory (Section~\ref{sec:related}); weighting the lags turns it into a bound on value.
By the Cauchy--Schwarz inequality, no memory with $M$ states, deterministic or randomized as in Theorem~\ref{thm:frontier}(ii), has value above $\sqrt{(\ln M)/2}\,\|w\|_2$, and among recall profiles with the same $\sum_\ell (r_\ell - 1/V)^2$ the profile proportional to $w$ has the largest value.
The exponent $1/2$ separates two regimes.
If $w_\ell = \ell^{-b}$ with $b \le 1/2$, the memory of Theorem~\ref{thm:multiscale} with $2J$ bits has value at least $J (\ln 2)/(2\sqrt 2)$ over its first $2^{J+1}-2$ lags, which grows linearly with its bits. At $b = 1/2$ this value is at least $1/(2\sqrt 2)$ of the largest value that any memory with $4^J$ states can have over the same lags, whereas a window of $k$ binary values has value at most $\sqrt k$.
If instead $w_\ell \le c\,\ell^{-b}$ with $b > 1/2$ at every lag, no memory with $M$ states has value above $c\sqrt{b\ln M/(2b-1)}$, however many lags the task spans; this bound grows only as the square root of the number of state bits, $\log_2 M$, and is at most $c\sqrt{\ln M}$ for $b \ge 1$.
We prove these statements in Lean (Appendix~\ref{app:lean}); they are short corollaries of Theorems~\ref{thm:frontier}, \ref{thm:forgetting} and~\ref{thm:multiscale}.

\paragraph{The best allocation of recall over lags.}
The divergence budget of Theorem~\ref{thm:frontier} also determines which recall profiles over the lags of such a task have the largest value for their summed divergence from chance.
For every memory with $M$ states and every real $\theta$, $\theta \sum_\ell w_\ell r_\ell \le \ln M + \sum_\ell \ln\big(e^{\theta w_\ell}/V + 1 - 1/V\big)$, a free-energy bound that follows from Theorem~\ref{thm:frontier} and the Gibbs variational inequality, the Donsker--Varadhan formula for the KL divergence \citep{donsker1975asymptotic}.
Among recall profiles whose summed divergence from chance is at most that of the Fermi--Dirac profile $r_\ell = 1/\big(1 + (V-1)e^{-\theta w_\ell}\big)$, for $\theta > 0$, this profile has the largest value, so no memory whose $\ln M$ is at most that divergence has a larger value; its recall rises with the lag's weight $w_\ell$.
If the value is instead counted in log-loss and $w_\ell$ does not increase with the lag, no memory with $M$ states has a larger value than $\sum_\ell w_\ell \min\big(\ln V, \max(0, \ln M - (\ell - 1)\ln V)\big)$.
The Fermi--Dirac value never exceeds the Cauchy--Schwarz bound above, which follows from the same divergence budget.
The logit form of an optimum under an information cost is classical in bounded rationality \citep{ortega2012thermodynamics,ortega2015information} and rational inattention \citep{sims2003implications,matejka2015rational,fosgerau2017discrete}, and rate-distortion allocations of bits across the tokens of a key-value cache are known \citep{zhang2026rdkv,laus2026transform}; we prove the allocation of recall over lags in Lean (Appendix~\ref{app:lean}).
A registered test of one allocation rule for a trained state was uninformative.
In a 12-layer KDA language model \citep{kimilinear} trained from scratch on 0.5B tokens, we predicted that decay channels concentrated at slow time scales, the layout that a simulation of a delta-rule memory favoured, would let the model copy 48-token strings better than channels spread evenly over twelve octaves of time scale, at gaps of 1{,}024 to 4{,}096 tokens and at a cost of at most 0.015 nats per token of validation loss.
Prior work shifts the decays of Gated DeltaNet toward slow time scales for long-range retrieval, keeping some fast ones \citep{liu2026spectralshift}, and proposes the even layout's geometric spacing of decay rates \citep{cao2026decay,feng2026dami}.
At gaps of 1{,}024 to 4{,}096 tokens no model copied, whatever its decays (copy accuracy at most 0.002); choosing those gaps was a design error in our registration.
The registered futility rule therefore stopped the test after one seed, with the verdict NOT SUPPORTED; in that seed the slow channels cost 0.022 nats per token and did not lower copying at gaps of 16 to 64 tokens (Supplement~\ref{supp:prereg}).
The even layout was itself the subject of a second registered test, in three seeds: we predicted that with it the model would forget at the critical rate and copy more than with decays learned in training at gaps of 1{,}024 to 4{,}096 tokens.
It was NOT SUPPORTED: with the even layout the model forgot 48-token strings in a cliff, as it did with the learned decays, and its validation loss was 0.022 nats per token higher than with them (Supplement~\ref{supp:prereg}).
Imposing a distribution of time scales for power-law memory is not new: LSTM language models whose unit time scales follow an inverse gamma distribution capture power-law decay \citep{mahto2021multitimescale}.

\paragraph{Tightness.}
The accuracy form is attained with equality (Theorem~\ref{thm:frontier}(iv)), but for binary values the memory that attains it does not attain the squared form: storing $k$ values exactly gives $\sum_\ell (r_\ell - 1/2)^2 = k/4$, which is 0.72 of the bound $(k \ln 2)/2$.

\paragraph{Simulated streaming memories.}
We simulated streaming memories on streams of $2^{15}$ uniform random bits, 400 trials each (Figure~\ref{fig:forgetting}a).
A multi-scale majority memory maintained online with 149 bits forgets as a power law with fitted slope $-0.498$ over lags spanning a factor of 523, inside the registered band from $-0.62$ to $-0.38$.
At lags from 8{,}192 to 16{,}383 it still recalls above chance (excess $0.0051 \pm 0.0002$), whereas gated linear-attention and delta-rule memories with 2{,}048 bits are at chance there.
A first-in-first-out buffer forgets in a cliff.
A hashed one-slot table and the gated memories decay faster and faster, except a gated Hebbian memory with decay 0.999, whose excess stays between 0.10 and 0.14 for the first 255 lags and then falls; that curve failed the registered test for accelerating decay.
Every simulated memory obeys Theorem~\ref{thm:forgetting}; the multi-scale memory uses 6.0\% of its bound, so its constant is far from optimal.

\section{Adding facts at inference: weights or a bounded store}
\label{app:facts}

\paragraph{Adding facts at inference: weights or a bounded store.}
Whether new facts belong in a model's weights or in a store beside it is an old question \citep{ovadia2023finetuning,mitchell2022serac,hartvigsen2023grace,zhong2023mquake,wang2024wise,krause2018dynamic,huang2026allot,chlon2026thoughts} (Supplement~\ref{supp:related}); we claim no novelty for the comparison. A learner held to a per-context budget cannot create a new greedy answer where the frozen model is confident: if the adapted next-token distribution $p_1$ satisfies $\mathrm{KL}(p_0 \,\|\, p_1) \le \kappa$ at a context and the frozen distribution $p_0$ gives a token $a$ a probability higher than that of a token $b$ by more than $\sqrt{2\kappa}$, then $p_1$ still gives $a$ the higher probability, a corollary of Pinsker's inequality \citep{canonne2022short} that we prove in Lean (Appendix~\ref{app:lean}). A per-context output clip at $\kappa = 0.01$ nats kept 35--60\% of dynamic evaluation's log-loss gain on three Gemma-3 models, but it cannot make a newly read fact the greedy answer wherever the frozen model prefers another token by more than $\sqrt{2\kappa}$, about 0.141; a store that acts only where verified evidence matches, such as the pointer index, changes the prediction only where it fires.

\paragraph{The cost of learning in the weights.}
Test-time learning in the weights also changes what a model predicts on unrelated text. Under dynamic evaluation \citep{krause2018dynamic}, one optimizer step after each chunk of 256 tokens, with no earlier chunk in context (Appendix~\ref{app:protocol}), we measured the gain as the drop in per-token loss against the frozen model and the forgetting as $\mathrm{KL}(p_0 \,\|\, p_1)$ on held-out FineWeb-Edu text \citep{penedo2024fineweb}.

\begin{figure}[t]
\centering
\includegraphics[width=0.68\linewidth]{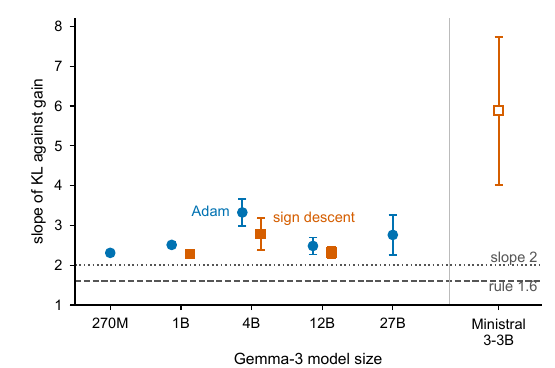}
\caption{Every Gemma configuration with a registered prediction replicated above our registered rule of 1.6 (new 27B runs: no prediction); the 4B direction and Ministral-3-3B value predictions failed. Points: mean slopes of the held-out KL against the gain under test-time learning, with 95\% $t$-intervals over repeated runs; dashed line: the rule, 1.6; dotted line: the second-order slope, 2.}
\label{fig:slopes}
\end{figure}

Between the two smallest learning rates whose gain interval excludes zero, we fit the log-log slope of this KL against the gain. We repeated each measurement on disjoint documents and held-out windows (Supplement~\ref{supp:prereg}). Under Adam \citep{kingma2015adam} the mean slope, with its 95\% $t$-interval, was 2.31 [2.29, 2.33] at 270M (instruction-tuned), 2.51 [2.44, 2.58] at 1B and 3.33 [2.99, 3.66] at 4B over four runs, and 2.48 [2.27, 2.70] at 12B and 2.76 [2.26, 3.26] at 27B over three runs \citep{gemmateam2025gemma3} (Figure~\ref{fig:slopes}). Under sign descent, Adam's first step at every step \citep{bernstein2018signsgd}, the mean slope was 2.28 [2.23, 2.34] at 1B, 2.78 [2.38, 3.18] at 4B and 2.32 [2.18, 2.46] at 12B. At 1B and 4B it was lower than Adam's on the same documents in all six paired runs. Every one of these runs had a slope of at least 1.6, our registered rule (we registered no prediction for the new 27B runs). Our registered guess that the first 4B run (3.10) was high by chance failed: all three new runs were higher. In Ministral-3-3B-Base \citep{liu2026ministral}, the one other pretrained family we tested, sign descent gave 5.88 [4.02, 7.74], outside our registered prediction of 1.8 to 3.2. There the two registered rates sit near the peak of the gain, so we read this two-point slope, after the result, as measuring a different regime.

The same rule failed in six variants of a 12-layer KDA language model \citep{kimilinear} trained from scratch on 0.5B tokens and adapted with Adam on 1{,}024-token chunks, with the earlier chunks in context (1.38 to 1.57). A slope near 2 is the classical second-order expectation, since the gain is first order in the weight change and the KL between nearby models second order, a quadratic form in the Fisher information \citep{lu2026secondorder}, the metric of the natural gradient \citep{amari1998natural,martens2020new} that elastic weight consolidation also uses \citep{kirkpatrick2017overcoming}. Prior studies relate the forgetting of fine-tuning to what is learned \citep{biderman2024lora}, find that it grows as a shifted power law in the fine-tuned parameters and update steps \citep{kalajdzievski2024scaling}, and find that it is determined by how far, in KL divergence, the fine-tuned model has moved from the base model on the new task \citep{shenfeld2025razor} (Supplement~\ref{supp:related}). What we add is the exponent of this relation for test-time steps taken from a pretrained model's weights, with forgetting measured as the KL on held-out text; we propose no new law.

\paragraph{How close do test-time updates come to their frontier?}
For an update $D$ of the weights, the gain on a document's continuation is $g^\top D$ to first order, and the KL to the model on its own text is $\tfrac12 D^\top F D$ to second order, with $F$ the Fisher information on that text.
At a KL budget $\kappa$, no update gains more than $\sqrt{2\kappa\, g^\top F^{-1} g}$, and the natural-gradient step along $F^{-1} g$ attains this frontier; this is the classical derivation of the natural gradient and of trust-region steps \citep{amari1998natural,kakade2001natural,schulman2015trust,martens2020new}.
Natural-gradient and Kronecker-factored updates that limit forgetting are established in continual learning and in the adaptation of language models \citep{kirkpatrick2017overcoming,ritter2018online,kao2021natural,khawand2026natural,garg2026fopng,saha2026grit,xiao2026curvdelta}.
We registered a measurement of how much of this frontier test-time updates of one mid-layer MLP down-projection reach, with $F$ estimated by damped Kronecker factors on the model's own text (K-FAC; \citealp{martens2015optimizing}), in the instruction-tuned Gemma-3-270M, Gemma-3-1B and Ministral-3-3B at an own-text KL of $10^{-3}$ nats per token, against Adam, sign descent, LoRA of rank 4 and a random direction (Appendix~\ref{app:protocol}).
Its registered verdict is KILLED (prediction P1: an efficiency of at least 0.9 in every model).
The natural-gradient step reached 1.071 (95\% interval 1.024--1.114) of the damped own-text K-FAC frontier estimate in Gemma-3-270M, so there the estimate lies below the true frontier, but only 0.559 (0.534--0.583) of it in Gemma-3-1B and 0.260 (0.221--0.292) in Ministral-3-3B: by our registered rule, second order did not describe test-time learning at the smallest budget in these two models.
The KL grew as the square of the step in every model (exponent 2.00); in Gemma-3-1B and Ministral-3-3B, the gain was 0.77 and 0.46 times its first-order value, and the measured KL along the natural-gradient direction was 1.9 and 3.1 times the damped K-FAC prediction.
At equal own-text KL, the natural gradient gained 3.75 (3.51--3.99) times as much as Adam in Gemma-3-270M and 2.53 (2.23--2.83) times in Gemma-3-1B, but 1.03 (0.14--1.72) times in Ministral-3-3B; three further seeds there, run as a measurement beside the test, gave 0.36 ($-1.79$--1.85), and with every down-projection updated it lost to Adam ($-1.14$, $-2.74$ to $-0.03$).
Our registered prediction of at least 1.5 times Adam's gain in every model therefore failed in Ministral-3-3B; the natural gradient did not bring the log-log slope of forgetting against gain closer to 2 than Adam's (2.05, 2.35 and 2.47 for this one-layer update) in any model; and a random direction gained nothing, as predicted.
Each arm's efficiency is measured against an in-sample frontier for each chunk, so it is small by construction; the ratios at equal KL compare the arms directly.
These disclosures apply to every number of this test (Supplement~\ref{supp:prereg}).
Before any data, we corrected a statement of the registration about which document ranges our CPU code tests had used, and we replaced every registered block of documents, windows and prompts, because those tests had touched some of them.
A tiny CPU pilot had led us to add a damping of 1 to the grid and to lower the smallest budget from $10^{-4}$ to $3\times10^{-5}$.
Five of the six runs stopped at their registered deadlines while other project jobs ran on the same machine, after 44, 28, 41, 18 and 19 of their 48, 48, 48, 24 and 24 planned documents; every cell kept at least half, as registered.
Two documents of the Gemma-3-270M run with every down-projection updated also lie in a development stream of another of our experiments.

Is it the Kronecker estimate of the curvature, or second order itself, that limits the efficiency at 3B?
In a further registered test we replaced the damped own-text K-FAC frontier estimate by a truncated, damped solve with the exact Fisher \citep{kunstner2019limitations} in its generalized Gauss--Newton form \citep{martens2020new}: three steps of conjugate gradients on exact Fisher-vector products \citep{pearlmutter1994fast,schraudolph2002fast}, as in Hessian-free optimisation and trust-region policy optimisation \citep{martens2010deep,schulman2015trust,pascanu2014revisiting}, preconditioned by K-FAC \citep{martens2015optimizing}. Kronecker-factored curvature estimates have also been refined in other ways \citep{george2018fast,rakhshan2026clean}.
The test used seven points from three fresh documents per model. The Fisher came from 48 of the frontier test's own-text windows, and the KL was measured on the same held-out own-text windows as in the frontier test above. Every threshold, including the validity condition below, was set after the frontier test's results were known (Supplement~\ref{supp:prereg}).
The solve did not change the update direction (cosine 0.99999 with K-FAC's at 3B). Along it, the exact quadratic form under-stated the measured KL by a factor of 2.8 at 3B and 2.9 at 1B. Both fall outside our registered range of 0.8 to 1.25, so that prediction failed. The 3B factor also exceeds the limit of 1.5 that we set for reading the kill.
The kill therefore could not be read. The efficiency at 3B was 0.45, below the registered kill threshold of 0.5 and short of the prediction of at least 0.8. But a sampled Fisher that under-states the curvature biases the efficiency low, so only a high value would have been readable. We claim nothing about second order from this test.
In a single step at this smallest budget and at equal measured KL, the update gained 3.9 times as much as Adam's first step at 3B, meeting the registered 1.5 times. Since its direction was K-FAC's, this compares K-FAC's direction with Adam's.
Along K-FAC's own direction, the measured KL was 5.3 times the undamped K-FAC prediction and 2.1 times the exact sampled-Fisher prediction.
The Gemma-3-1B documents are very likely also among the filler documents of the long-context retrieval tests, which measure no quantity of this test.
A final registered test, also designed after the results above (Supplement~\ref{supp:prereg}), changed three things: the exact operator carried K-FAC's own damping, the Fisher used all 256 own-text windows, and the solve took up to six steps.
It used six points from two fresh documents per model.
The direction still did not change (cosine 0.99998 with K-FAC's at 3B), and no solve reached its tolerance within six steps.
The exact quadratic form under-stated the measured KL by a factor of 2.2 at 3B and 4.3 at 1B, again above the limit of 1.5 for reading the kill.
The kill therefore could not be read a second time. The efficiency at 3B was 0.26, with the same low bias as above.
Under our registered stop rule, this ends our tests of second-order updates.
Three other registered predictions failed: a factor between 0.8 and 1.25 in both models, an efficiency of at least 0.8, and a gain of at least 1.2 times K-FAC's (it was 1.003 times).
The gain was 2.7 times that of Adam's first step at 3B, meeting the registered 1.5 times, but again along K-FAC's direction.
We claim nothing about second order from either test.
This test's Gemma-3-1B documents are very likely also among the filler documents of the long-context retrieval tests.

\paragraph{Keeping only the updates that the stream confirms.}
A store beside a frozen model has to choose what to keep. In a registered screen on synthetic facts that recur in FineWeb-Edu validation text \citep{penedo2024fineweb}, Gemma-3-1B wrote what it read as key-addressed tags, boosts of its output at the exact preceding contexts, into such a store, a cache \citep{grave2017cache} keyed by exact contexts \citep{liu2024infinigram}, and kept a tag only when a betting test of the tag's clipped and hedged log-likelihood advantage on the tokens that followed it in the same stream rejected the null of no benefit \citep{ramdas2023savi,waudbysmith2024betting}. With levels that sum to $\alpha$ over the tags' creation order, the probability that any tag is ever kept while its cumulative conditional benefit since it was made is not positive is at most $\alpha$, for every stream; we prove this in Lean (Appendix~\ref{app:lean}). Here forgetting is $\mathrm{KL}(p_0 \,\|\, p_1)$ on text sampled from the frozen model (own-text KL). With 6-token keys the screen was a NO GO: keeping every tag forgot almost nothing (own-text KL below $10^{-3}$ nats per token), so the test had nothing to prevent. With 3-token keys the registered primary prediction held in all three test seeds: the store's own-text forgetting was at most $2 \times 10^{-5}$ of keep-everything's, below the registered limit of a fifth, and its loss drift on held-out text no larger. The store kept 0.96--1.05 times keep-everything's gain on recurring facts with 1.2--1.4\% of the writes, and Ministral-3-3B-Base \citep{liu2026ministral} also met the primary prediction. That criterion is not specific to the test: in a check we did not register, writing a random 1.3\% of the tags, or the first tags up to the same number, also met it. A registered confirmatory screen on Gemma-3-12B and Ministral-3-14B-Base, with the comparison with random and first-come writes co-primary at the test's number of writes, was a NO GO: the store again forgot at most 0.064 of what keeping every tag forgot, but in one 12B seed its advantage in recurring-fact gain over random or first-come writes was not significant and it forgot more of the model's own text than both, and on Ministral-3-14B-Base it forgot more of the model's own text than first-come writes in both seeds; so it is not established that the test's choice beats a random or first-come choice at the same number of writes (Supplement~\ref{supp:prereg} also gives the secondary predictions, two failed predictions and a comparison with LoRA \citep{hu2021lora}). Each ingredient is known \citep{krause2018dynamic,krause2019dynamic,rannentriki2024revisiting,gulati2026eats,bar2024protected,choe2021forecasters,chlon2026thoughts}; the closest are statistical tests that admit each update of a model or agent \citep{wang2026sage,gao2026trust,wu2025sgm,shawn2026pace,tangri2026dejavu,balachandran2026discern}, one of them from our group \citep{sengupta2026sea}, and error spent over creation order for decisions in a stream \citep{oda2026evidence} (Supplement~\ref{supp:related}); we found no work that keeps or drops a language model's test-time updates one at a time by such a test on the tokens that follow each update in the same stream.

\section{Registered predictions and their outcomes}
\label{app:prereg}

This appendix gives four registered tests that the main text reports in detail; Supplement~\ref{supp:prereg} gives every other registered prediction with its outcome.

\paragraph{Where the far-context gain lives, in a second family (Section~\ref{sec:share}).}
We registered the test of where the far gain lives, with its rules unchanged, for Ministral-3-3B and Ministral-3-14B at 16{,}384 tokens, on documents of their own (Appendix~\ref{app:protocol}): 38 prose and 32 code documents for the 3B and 49 and 32 for the 14B, the numbers that a registered time budget allowed.
Neither model fired the kill rule. The registered verdict is SPARSE for Ministral-3-14B and MIXED for Ministral-3-3B: on prose, where the exact index has no right token, the 3B's 128 keys recover 0.77 of the gain, below the 0.80 that SPARSE requires.

\begin{center}
\footnotesize
\begin{tabular}{p{0.75\linewidth}p{0.19\linewidth}}
\toprule
prediction & outcome \\
\midrule
the oracle's 128 keys recover 0.72--0.92 (prose) and 0.90--0.99 (code) of the far gain in Ministral-3-3B, and 0.78--0.95 and 0.92--0.99 in Ministral-3-14B & held (0.82, 0.96; 0.89, 0.97) \\
where the exact index has no right token, they recover 0.65--0.90 of the prose gain in Ministral-3-3B and 0.72--0.93 in Ministral-3-14B & held (0.77; 0.87) \\
the share grows with $k$ from 8 to 512 keys in both models & held \\
the 8 best far keys recover at least half of the far gain in both domains & failed for Ministral-3-3B (0.42 on prose); held for Ministral-3-14B \\
the 128 keys hold at least 0.6 of the far attention weight & failed in both models (0.49--0.56) \\
on prose the share of the 128 keys grows from Ministral-3-3B to -8B to -14B & held (0.82, 0.86, 0.89) \\
\bottomrule
\end{tabular}
\end{center}

\paragraph{Summaries of unread keys at a constant budget (Section~\ref{sec:share}).}
We registered a test in Gemma-3-4B of a constant budget of 128 exact far keys per head, chosen by the oracle or by IVF-PQ, with and without one summary for each probed IVF cell. A summary stands in for the cell's keys that were not read exactly: it enters the softmax with the count of those keys times the exponential of their mean score, and with their mean value. By Jensen's inequality its weight is at most the unread keys' true weight, and the smoke test checked this on every query.
We ran 8 prose and 8 code documents at 32K, 64K and 128K tokens. Every length counted and no kill rule fired.
The registered rule was GO if the IVF-PQ arm with summaries kept its 32K share within 0.05 at 64K and 128K in both domains and the summaries added at least 0.02 of the prose far gain at 128K; KILL if they added less than 0.02, or if the arm's share at 128K fell by more than 0.05 in either domain; and PARTIAL otherwise.
The verdict was KILL: with summaries, the IVF-PQ arm fell from 0.98 to 0.89 on prose and from 0.99 to 0.93 on code between 32K and 128K tokens, although the summaries added 0.18 of the prose far gain at 128K.
Its key-scoring work per query grew about as $N^{0.23}$ (prose) and $N^{0.25}$ (code), counting the cell scores.
In a descriptive reading, the oracle's selection with the same summaries fell by only 0.03 (prose) and 0.01 (code), so most of the fall came from IVF-PQ's selection at a constant budget, not from the summaries.

\begin{center}
\footnotesize
\begin{tabular}{p{0.75\linewidth}p{0.19\linewidth}}
\toprule
prediction & outcome \\
\midrule
the summaries do not hurt at 32K & held \\
the summaries add $-0.01$ to $0.10$ of the prose far gain at 128K & failed (0.18) \\
the IVF-PQ arm with summaries keeps its 32K share at 64K and 128K & failed \\
at 128K, the oracle's selection with summaries beats IVF-PQ's by at most 0.02 on code & failed (0.05) \\
the summaries' weight is 0.10--0.80 of the unread keys' true weight on prose & held (0.27) \\
without summaries, IVF-PQ's share on code falls by at most 0.05 from 32K to 128K & failed ($-0.09$) \\
the work is sub-linear & held \\
\bottomrule
\end{tabular}
\end{center}

Three of these seven blind predictions held. Three further predictions were written after the results of the square-root-budget test in Gemma-3-4B and are not counted (not blind, $\dagger$).
The idea of exact attention on a few keys plus summaries of the rest is published: multipole attention \citep{hooper2025multipole}, PQ-HSA \citep{shao2026pqhsa}, MuSe \citep{mitchell2025muse}, clustered attention \citep{vyas2020clustered}, RetroInfer \citep{chen2025retroinfer}, OpenAttention \citep{yu2026openattention} and stratified sparse attention \citep{joshi2026ssa}; summaries of omitted keys also appear in MomentKV \citep{li2026momentkv}, ResKV \citep{zhan2026reskv} and CORE \citep{liu2026core}. This test measures only whether such summaries keep the far gain at a constant budget in a pretrained model as the context grows.

\paragraph{Window, budget, count tables and index together (Section~\ref{sec:share}).}
We registered a decomposition of the far-context gain at 32K and 64K tokens into four parts: the window ($W$), the square-root far-key budget ($K$, read by IVF-PQ as in Section~\ref{sec:sqrtbudget}: 128 keys at 32K and 181 at 64K), the count tables of our companion paper~\citep{wang2026countrepeats} ($C$) and the verified pointer index ($X$). It reuses the records of the tests above in Gemma-3-4B and Ministral-3-3B; $C$ and $X$ are mixed into the model's predictions at fixed weights.
Factorial and additivity analyses of combined mechanisms are known \citep{zhang2026ascent,zhang2026compose}. A related replicated factorial study by one of us asks whether published training ingredients of small language models add up \citep{sengupta2026ingredients}; here the parts are inference-time memories of frozen pretrained models.
A headroom probe first required that full attention beat the best tuned eviction baseline of our retention screen (Appendix~\ref{app:against}) at 128 kept keys by at least 0.02 nats per token; it did (0.050 on prose, 0.119 on code).
The verdict was PARTIAL, with no kill. The index $X$ adds nothing once $K$ is read: it gains 0.005--0.072 nats per token over the window alone, but between $-0.0002$ and $+0.0001$ over the window and the budget, in all 8 cells.
On unseen text at 64K, the assembly of all four parts lies 0.012--0.028 nats per token above full attention, while IVF-PQ scores 2.6--3.5\% of the far keys; reading few keys near full attention's quality by retrieval over a stored context is known \citep{liu2024retrievalattention,xiao2024infllm,fountas2025emllm,chen2024magicpig,zheng2026rosatuning,ahmed2026pcaf,grave2017unbounded}. We had predicted at most 0.02 on unseen text and a lower loss than full attention on text seen in training; Ministral-3-3B's prose exceeded 0.02 on unseen text, and on code the seen positions were not better than full attention in either model.
The count tables help on prose, which they had counted (recall of training text; our companion paper~\citep{wang2026countrepeats}), and slightly hurt on code; our prediction that they act alike with the budget and with full attention failed only in the two 64K code cells, where their gain is negative.
A secondary arm in Ministral-3-8B gave the same statuses.

\paragraph{A registered test on task metrics (Section~\ref{sec:sqrtbudget}).}
\label{app:tasks}
We score our own arms (the 1{,}024-token window, the square-root top-$k$ oracle, square-root IVF-PQ and a bounded retention rule) on locally generated RULER-style tasks \citep{hsieh2024ruler}, Lost in the Middle \citep{liu2023lost}, QuALITY \citep{pang2022quality} and BABILong-style tasks \citep{kuratov2024babilong,weston2016babi}, teacher-forced, with sparse attention at every position or only at the question and answer positions, and compare each arm's share of full attention's task score with its share of the far-context loss gain. Sparse attention and key-value retrieval have been evaluated on such suites before \citep{nawrot2025sparse,li2024scbench,yuan2024kvbench}, and perplexity is known not to track long-context task ability \citep{hu2024perplexity,fang2024perplexity}; we claim only these measurements, for our arms and models.
The oracle and IVF-PQ read the far keys per head of the square-root budget of Section~\ref{sec:sqrtbudget}, and the bounded retention rule is that of Appendix~\ref{app:against}, at the same budget. We ran Gemma-3-4B, Gemma-3-12B and Ministral-3-3B at 32K, 64K and 128K tokens and Ministral-3-8B at 32K and 64K; after the registered cut to 10 of 18 contexts per cell, the key-value task rests on one context of 32 questions per cell.
We registered before any data that the loss-based result does not transfer if, at 131{,}072 tokens, the oracle or IVF-PQ keeps less than 80\% of full attention's exact-match gain on the multi-key needle or the key-value task in at least two of the three models run at that length. A cell is informative if full attention's accuracy exceeds the window's by at least 0.15, with the lower end of the bootstrap interval of the difference above 0.05. That rule fired, and the verdict is DOES NOT TRANSFER (Table~\ref{tab:tasks-verdict}). Gemma-3-4B was not informative at that length (5 of 32 correct under full attention).
\begin{table}[t]
\centering
\footnotesize
\caption{The two cells that decide the registered verdict: exact key-value retrieval at 131{,}072 tokens, 32 questions, sparse attention at every position. A share is the arm's correct answers over full attention's (the window answers none).}
\label{tab:tasks-verdict}
\begin{tabular}{lccccc}
\toprule
model & full & oracle & IVF-PQ & oracle's share & IVF-PQ's share \\
\midrule
Gemma-3-12B & 14/32 & 3/32 & 2/32 & 0.21 & 0.14 \\
Ministral-3-3B & 18/32 & 0/32 & 1/32 & 0.00 & 0.06 \\
\bottomrule
\end{tabular}
\end{table}
\begin{center}
\footnotesize
\begin{tabular}{p{0.55\linewidth}p{0.39\linewidth}}
\toprule
prediction & outcome \\
\midrule
E1: full attention reaches 0.80 exact match on the multi-key needle task at 32K in every model & failed (0 of 32 in all four models; a diagnostic after the data follows) \\
P1: the 1{,}024-token window fails far retrieval & held (0 of 32 on the multi-key needle and key-value tasks in all 22 cell-tasks) \\
P2: the square-root oracle keeps the task (share at least 0.90 on the multi-key needle and key-value tasks, at least 0.80 on the others) & failed (key-value: at least 0.90 only in Gemma-3-12B at 32K) \\
P3: IVF-PQ keeps the oracle's task share (ratio at least 0.90 in at least 90\% of the informative cells, and a mean ratio of at least 0.95 on the multi-key needle at 131{,}072 tokens) & failed (4 of 10 informative key-value cells; second clause not defined, no informative cell) \\
P4: the bounded retention rule fails retrieval (share at most 0.50) & held (0 of 32 on key-value in every informative cell; a GPU check on smoke contexts of all four models found that the rule never kept more far keys than its budget) \\
P5: comprehension keeps less than retrieval & not tested (no informative multi-key needle cell) \\
P6: sparse attention only at the question and answer hurts no more than sparse attention everywhere (within 0.05 in at least 80\% of the pairs) & failed (34 of 62 pairs) \\
\bottomrule
\end{tabular}
\end{center}
Descriptively, on the same answer tokens, the oracle's share of the gain in the answers' gold log-probability stayed at 0.67 to 1.00, while its share of exact answers was at most 0.29 in 7 of the 10 informative key-value cells (Table~\ref{tab:tasks-kv}). In Ministral-3-8B at 32K, for example, the oracle kept 0.98 of the log-probability gain and none of the exact answers. The log-probability was a registered descriptive measure; its form as a share was computed after the data.
\begin{table}[t]
\centering
\footnotesize
\caption{Exact key-value retrieval in the 10 informative cells: shares of full attention's correct answers (accuracy) against shares of its gain in the answers' gold log-probability (loss), for sparse attention at every position (A) or only at the question and answer (B). The loss shares are descriptive, in a form computed after the data.}
\label{tab:tasks-kv}
\begin{tabular}{lcccccccc}
\toprule
 & & full & \multicolumn{2}{c}{accuracy, A} & \multicolumn{2}{c}{accuracy, B} & \multicolumn{2}{c}{loss, A} \\
model & length & correct & oracle & IVF-PQ & oracle & IVF-PQ & oracle & IVF-PQ \\
\midrule
Gemma-3-4B & 32K & 21/32 & 0.29 & 0.24 & 0.38 & 0.43 & 0.88 & 0.88 \\
Gemma-3-4B & 64K & 11/32 & 0.27 & 0.18 & 0.18 & 0.64 & 0.78 & 0.88 \\
Gemma-3-12B & 32K & 31/32 & 1.00 & 0.90 & 1.00 & 0.87 & 1.00 & 1.00 \\
Gemma-3-12B & 64K & 32/32 & 0.81 & 0.78 & 0.84 & 0.81 & 0.99 & 0.99 \\
Gemma-3-12B & 128K & 14/32 & 0.21 & 0.14 & 0.14 & 0.07 & 0.67 & 0.67 \\
Ministral-3-3B & 32K & 32/32 & 0.53 & 0.69 & 0.66 & 0.63 & 0.97 & 0.98 \\
Ministral-3-3B & 64K & 26/32 & 0.23 & 0.31 & 0.42 & 0.35 & 0.89 & 0.92 \\
Ministral-3-3B & 128K & 18/32 & 0.00 & 0.06 & 0.17 & 0.17 & 0.79 & 0.85 \\
Ministral-3-8B & 32K & 27/32 & 0.00 & 0.04 & 0.89 & 0.70 & 0.98 & 0.99 \\
Ministral-3-8B & 64K & 31/32 & 0.13 & 0.00 & 0.68 & 0.48 & 0.96 & 0.96 \\
\bottomrule
\end{tabular}
\end{table}
Descriptively, in Ministral-3, whose layers all attend globally, sparse attention while the context is read broke much of the retrieval, and sparse attention only at the question and answer kept far more of it for the oracle (0 against 24 of 32 in Ministral-3-8B at 32K); in Gemma-3 the oracle's two shares were within 0.10. The main text makes no claim about the two modes. The bounded retention rule answered no key-value question in any informative cell.
Exploratory, after the data: under full attention the first answer token of the multi-key needle task was never the most likely token, in any cell, consistent with the model continuing the needle's own format after the task's answer prefix; given the first token, the rest of the answer was retrieved (in Ministral-3-8B at 32K, 24 of 32 under full attention, 19 under the oracle and none under the window). Teacher-forced exact match is fragile to answer formatting, and by the registered rule the task had no informative cell.
With 32 questions per cell, 95\% bootstrap intervals have half-widths of up to about 0.17 in accuracy and 0.45 in the shares; at 131{,}072 tokens the upper ends of the deciding shares are 0.46 and 0.36 (Gemma-3-12B) and 0 and 0.18 (Ministral-3-3B), all below the registered 0.80. Shares in cells where full attention answers few questions are noisy. In bfloat16 smoke tests of Gemma-3-4B and Ministral-3-3B (two questions and three arms each), scoring the questions packed after one context instead of one per pass changed gold log-probabilities by at most 0.12 in Gemma-3-4B and $2\cdot10^{-4}$ in Ministral-3-3B, changing which questions share a pass changed them by at most $2\cdot10^{-4}$, and no answer-token argmax changed. The question-answering passages are Wikipedia text under CC BY-SA 3.0 \citep{kwiatkowski2019natural,lee2019latent}; we release neither the passages nor the packed prompts. From QuALITY we used only articles under CC BY or in the public domain.

\section{Protocol details}
\label{app:protocol}

\paragraph{Exact recall in Gemma-3-1B.}
The model ran in bfloat16 through a plain PyTorch implementation that matches the reference implementation.
The full and the windowed model ran the same masked attention kernel, so that they differ only in the mask.
We used the model's weights, and those of the other Gemma 3 models in Section~\ref{sec:c5}, under the Gemma Terms of Use.
The windowed condition lets query $t$ see key $j$ if and only if $j = 0$ or $t - W < j \le t$.
Prose documents are the first 256 FineWeb-Edu documents of at least 16{,}384 tokens in a fixed shard order; code documents concatenate the Python files of one installed package in sorted path order, skipping files over 200 KB.
In the finite index, a key's slot is given by the top $\log_2 B$ bits of a seeded 64-bit mix of its 64-bit hash, with one seed throughout.
The predicted share uses, at each position, the orders whose exact pointer verifies, ranked by match length and then by recency, with $F_i$ counted among the keys written to the index after the pointer and before the query.

\paragraph{Key-value recall.}
All models ran with bfloat16 weights in the transformers library \citep{wolf2020transformers} (version 5.23) with PyTorch's scaled dot-product attention \citep{paszke2019pytorch,ansel2024pytorch2}, one A100 GPU per model.
The layer counts of Section~\ref{sec:c5} are those of the configurations we loaded.
After the context, a query block repeats $\min(K, 16)$ stored keys in random order, and one key that was never stored as a control; one teacher-forced pass scores every query.
The index arm runs the exact index on each model's token ids, with nine orders from 2 to 32 tokens, and copies the value by following the winning pointer.
Each model tokenizes the same text; the text around the pairs comes from FineWeb-Edu validation documents, cut so that the context has $N$ tokens, within 0.5\% and never more.
The control query asks for a key that was never stored; its value's log-probability stayed near $-\ln 10^6$ in every cell that worked.
Every model split each queried six-digit value into six tokens, one per digit; with per-digit tokens the $10^6$ values are distinct token sequences of equal length, so their teacher-forced probabilities add up to at most 1, as Theorem~\ref{thm:logloss} requires.
In the filler arm, Mamba-Codestral read one stored pair, then 1K, 4K or 16K tokens of filler, either novel FineWeb-Edu text or one 64-token passage repeated, and then the query; each arm had 24 prompts at each length.
For Mamba-Codestral we had registered that one 64-token passage repeated as filler erases at least 20 points less than novel filler of the same length.
Novel filler erased too little to test this: after 4K and 16K tokens of it the model still recalled 100\% and 88\% of single stored pairs, and 100\% and 96\% after the repeated passage.
State bits are the sizes of every tensor in the cache each model returned after the context, by data type (Table~\ref{tab:state}); for Mamba-Codestral they are 2{,}147{,}483{,}648 bits of state in 32-bit precision and 41{,}943{,}040 bits of convolution buffers in 16-bit precision, the same at every length.
In exploratory runs, gemma-3-4b recalled 94\% of the values with 65{,}024 context tokens, where no prompt exceeded 65{,}218 tokens, and none with 65{,}600 context tokens, where prompts reached 65{,}795 tokens: the failure begins near $2^{16} = 65{,}536$ tokens per prompt.
The gemma-3-12b model, whose 64K cells failed in our software stack (Section~\ref{sec:c5}), recalled 100\% of the values at 16K and 98\% at 32K tokens in exploratory runs.

\paragraph{Oracle far attention.}
The model, the documents and the window are those of Section~\ref{sec:share}; all 256 prose and 142 code documents were scored, and nothing was fitted.
For $k \in \{8, 32, 128, 512\}$, every global layer let each head and query $t$ see, besides the first token and the last 1{,}024 positions, the $k$ far keys $j \le t - 1{,}024$ with the largest logits $q_t \cdot k_j$ of the same forward pass.
The recovered share is the mean loss reduction over positions $t \ge 1{,}024$ divided by the far-context gain, with intervals from 2{,}000 document resamples.
Gemma-3-12B and -27B run through a chunked attention path that never forms the full mask; running Gemma-3-1B through the same path changes its 128-key share by at most 0.0005.

\paragraph{Cheap search.}
The model, documents, window and positions are those of the oracle test, and every generator ran through the same per-head masks on the global layers; each gave a head and query at most 128 far keys, besides the first token and the window.
Pages are aligned blocks of 16 keys (the first token excluded) whose bound is $\sum_d \max(q_d m_d, q_d M_d)$ for the coordinatewise minimum $m$ and maximum $M$ of all their keys; a page is eligible if it holds a far key, the 8 eligible pages with the largest bounds are chosen, and only their far keys are read.
Hashing uses 16 tables of 8 random-sign bits, seeded per layer and head; the candidates are the far keys that share the query's bucket in any table, reranked exactly when there are more than 128.
Product quantization splits the 256 key dimensions into 32 subspaces with 256 centroids each, fitted per document, layer and key-value head by 10 iterations of $k$-means on the far keys, and reranks the 256 best approximate scores exactly.
The index generator takes, for each context order whose exact far pointer $p$ hits, the far positions $p-1, \dots, p+3$ around the key that follows the earlier occurrence, at most 25 keys, the same in every head and layer; the union adds the 6 pages with the largest bounds, at most 121 keys.
The controls take the 128 far keys nearest the window, the first 128, or 128 at random.
The registered cost of a query is its key-scoring work, in units of one exact score $q \cdot k_j$, divided by its number of far keys, averaged over queries $t \ge 1{,}024$, heads and global layers: 2 units per page for the bounds; 128 units for the query's hash bits plus one per candidate; 1/8 unit per far key for the approximate scores plus one per reranked key, without the lookup tables; nothing for the index and the controls.
A second cost divides the total work by the total number of far keys; it was reported but did not decide.
For Ministral-3-8B-Base, the documents are the first 64 prose and 32 code documents of the second model's test, truncated to their first 16{,}384 tokens.
Every one of its 34 layers and 32 query heads selects at most 128 far keys, through an attention function that builds a boolean mask per query head for chunks of 1{,}024 queries and calls PyTorch's scaled dot-product attention with the same memory-efficient kernel for every condition.
Page search, the index's candidates (computed on Ministral's tokens), their union and the nearest far keys were run; a rule registered before the Gemma-3-1B results would have added hashing or product quantization had it chosen one of them, and it chose the union.
In Lean we prove what makes page search and reranking exact when they are run to completion (Appendix~\ref{app:lean}): a page's bound is at least every score in the page, so page search that stops once no unread page's bound exceeds the $k$-th best exact score found returns $k$ keys with the largest scores.
We also prove that if every approximate score is within $\varepsilon$ of the exact one, every key with one of the $k$ largest exact scores has an approximate score at least the $k$-th largest approximate score minus $2\varepsilon$, so an exact rerank of the keys at or above that threshold returns $k$ keys with the largest exact scores.
The registered generators stop at a fixed budget, so these guarantees do not cover them.

\paragraph{Sub-linear search.}
The model and the positions ($t \ge 1{,}024$) are those of the oracle test; the documents, all of at least 65{,}024 tokens, are the first 48 such FineWeb-Edu training documents \citep{penedo2024fineweb} and the first 32 such Python package units, each run at 16{,}384, 32{,}768 and 65{,}024 tokens; every search ran per document, layer and key-value head, and kept the 128 best far keys it found for each head and query.
The inverted-file index clustered the keys by $k$-means into about $\sqrt N$ cells, probed the 16 cells whose centroids score highest against the query, scored the far keys in them with product-quantized codes (32 subspaces of 256 centroids) and reranked the 256 best exactly.
The graph linked each key to its 16 nearest keys by inner product and searched it with a beam of width 32, starting from the earliest key of each of the 8 cells of that index whose centroids score highest against the query.
The online index assigned blocks of 256 keys to running centroids as the keys arrived, split its most populous cell while it had fewer cells than the square root of the number of keys, probed 8 cells and scored their far keys exactly, together with the at most 255 far keys that arrived after its last snapshot.
The registered cost of a query is the key-scoring work of the search, in units of one exact score, as for the cheap searches; for the inverted-file index it leaves out the lookup tables of product quantization, 256 exact scores per query and head.
The repeat in Gemma-3-12B ran at 32{,}768, 65{,}536 and 131{,}072 tokens, all within the model's context of 131{,}072 tokens, on all 8 FineWeb-Edu training documents of at least 131{,}072 tokens in the shards we used and the first 16 Python package units of at least that length, of which its compute budget allowed 7 and 11. Each index was built per key-value head and served that head's two query heads, with the arms and parameters above as functions of the length.

\paragraph{Sub-linear search with a growing budget.}
The second 12B test kept $\mathrm{round}(128\,(N/32\text{K})^b)$ far keys per head and query, with the repeat's model, lengths, positions and selection code, on all 8 prose documents of at least 131{,}072 tokens and 15 of the 16 code units; the code item's registered time budget of 5.4 hours ran out before the 16th.
IVF-PQ probed $\mathrm{round}(16\,(K/128)\sqrt{32\text{K}/N})$ cells, so that the keys probed per selected key stayed at their 32K level (16 cells at every length with $b = 1/2$; 16, 23 and 32 with $b = 1$), with the repeat's cells and product quantizer, and reranked up to twice as many candidates as it kept, by their exact scores.
Random far keys were drawn at the larger budget, $b = 1$, for the validity check of Supplement~\ref{supp:prereg}; at 32K tokens both arms kept 128 far keys per head, as the repeat did.

\paragraph{The same test in a second family.}
A registered rule on the smoke tests' timing first drops the descriptive value-aware arm if 6 documents per domain would not fit an item's time budget, and then, for Ministral-3-3B only, the 128K length if they still would not fit.
Our first smoke tests ran past their time limit and showed that the items would not fit with every arm, so before any main run the rule dropped the descriptive value-aware arm in both models and the 128K length in Ministral-3-3B.
We then set the items' time budgets from the measured time per document.
Those smoke tests had printed the shares of one prose document; no prediction or decision rule changed afterwards.
Our first smoke tests also failed the registered parity check.
In bfloat16 at 4{,}096 tokens, our masked attention with no key masked and the model's own attention differed on average by 0.014--0.016 nats per token, more than the registered limit, because they use different attention kernels.
Before any main run, we therefore registered the check in float32 on the CPU instead, where the two agreed exactly on the first 2{,}048 tokens of a prose document.

\paragraph{Interference in Mamba-Codestral.}
In the first arm, each prompt holds a prefix of 1{,}536 tokens with $E \in \{0, 16\}$ earlier pairs, the target pair, a stretch of FineWeb-Edu text that holds $m \in \{0, 3, 16, 64\}$ later pairs and is sized so that the target's lag is about 3{,}900, 7{,}900 or 15{,}900 tokens, and a query block: the target first, then a key that was never stored, then up to four other stored pairs.
The cells $(E, m)$ are $(16, 0)$, $(16, 3)$, $(16, 16)$, $(16, 64)$, $(0, 0)$ and $(0, 64)$, with 48, 24 and 16 prompts per cell at the three lags.
In the second arm, 32 prompts of 16{,}384 tokens hold 256 pairs in the grid layout of Section~\ref{sec:c5} and query five pairs from each of the first, middle and last tenths of the list.
Every prompt had fewer than $2^{16}$ tokens, and the index arm recalled every stored value.

\paragraph{Forgetting curves.}
No prompt of the forgetting-curve streams of Section~\ref{sec:against} can make the bounds of Section~\ref{sec:limits} bind: a prompt of $N$ tokens from a vocabulary $\mathcal{V}$ holds at most $N \ln|\mathcal{V}|$ nats, below $3 \times 10^{-4}$ of $\ln M$ for every state we measured on these streams, and no state can recover more about the values, on average over them, than its prompt holds (Theorem~\ref{thm:logloss}, with the prompt as a memory of $|\mathcal{V}|^N$ states).

\paragraph{The best allocation in exact numerics (Section~\ref{sec:limits}).}
In exact numerics for binary values and $w_\ell = \ell^{-b}$ over 65{,}536 lags, with 32 to 8{,}192 bits of state, a window attains 90--96\% of the Fermi--Dirac value at $b = 1$ but only 45--70\% at $b = 1/2$, and at $b = 1$ the Cauchy--Schwarz bound exceeds the Fermi--Dirac value by a factor of 1.9 to 14.

\paragraph{Slow decay channels in a trained state.}
The three arms of the registered test of Section~\ref{sec:limits} were 12-layer KDA language models with equal state, trained from scratch with one recipe on 0.5B tokens of FineWeb-Edu in one data order, with the same initial weights for a given seed.
Each head's 128 decay channels were assigned to twelve octave bands of time constants: from the fastest octave to the slowest, 0, 0, 1, 1, 1, 2, 4, 7, 11, 18, 31 and 52 channels in S, and 10 or 11 in each octave in A1; A0 learned its decays.
Each model copied 256 strings of 48 tokens at each gap of 16, 32, \dots, 4{,}096 tokens, and its copy accuracy at a gap is the mean of the 256 strings' accuracies.
A0 and A1 ran three seeds each, and S ran one.

\paragraph{Evenly spread decay channels in a trained state.}
The second test compared the same A1 and A0 models, three seeds each: A1 kept each channel's time constant within its octave band, with about 1/12 of the channels in each octave, and A0 learned its decays; a control A2, with one seed, was initialized like A1 and then trained freely. The other settings were as for the first test.

\paragraph{How attention re-uses cached keys.}
We used Gemma-3 270M-it, 1B-pt and 4B-pt in bfloat16, on FineWeb-Edu prose and Python code at 16{,}384 tokens, with 12 test documents per model and domain, and measured the global attention layers only; the rules' decay parameters were calibrated on 4 other documents per model and domain.
A key counts as used by a query when the attention it receives, averaged over the query heads, is at least 0.01, and a re-use is a use within the next 256 queries.
For the power-law prediction we grouped the times since a key's last use into octaves and computed the log-odds of re-use in each octave.
We fitted them by least squares, weighting each octave by its number of observations, against the log of the octave's geometric midpoint for the power law and against the midpoint itself for the exponential.
In the screen, each cache kept the first token, a window of the last 1{,}024 tokens and the kept far keys, and evicted every 256 tokens by each rule's scores of its own attention; contrasts between rules are paired within the same engine, whose float32 version agrees with a single forward pass.

\paragraph{The same measurement in two more model lines.}
We repeated the measurement, inference only and with the same rules for uses and re-uses, on the base checkpoints Ministral-3-3B-Base-2512 and Ministral-3-8B-Base-2512 \citep{liu2026ministral} and on Mistral-7B-v0.1 \citep{jiang2023mistral}, in bfloat16, at 16{,}384 tokens, or 32{,}768 for Ministral-3-8B, with six documents per model and domain.
We captured the layers at the depths of Gemma-3's global layers, those whose index $l$, counted from 0, has $l + 1$ divisible by 6: layers 5, 11, 17 and 23 of Ministral-3-3B's 26, and layers 5, 11, 17, 23 and 29 of Ministral-3-8B's 34 and of Mistral-7B's 32, each with all 8 key-value heads.
The documents followed the Gemma-3 rule, re-encoded with each model's tokenizer: the prose documents were the first six Gemma-3 test documents of the same length, and the code documents were the Python package units in that rule's order on the machine that ran these models, whose list began with two units, setuptools and torch, before Gemma-3's.
Units shorter than the context were skipped, which left setuptools, torch, torchgen, tqdm, urllib3 and yaml for Ministral-3-3B; setuptools, torch, torchgen, tqdm, triton and urllib3 for Mistral-7B; and torch, torchgen, urllib3, yaml, fsspec/implementations and mpmath/calculus for Ministral-3-8B.
Mistral-7B attends within a sliding window of 4{,}096 tokens in every layer, so for it we kept a key at a block start $b$ only if all 256 queries of the outcome horizon can see it, that is, if its age $b - j$ is at most $4{,}096 - 256 = 3{,}840$ tokens; all lags then lie inside the window.
Ministral-3 multiplies its queries at position $t$ by $1 + 0.1 \ln(1 + \lfloor t / 16{,}384 \rfloor)$ before the attention call, so the captured probabilities include this scaling.
A registered smoke test checked before the runs that the captured probabilities agree with the Gemma-3 reference implementation on Gemma-3-1B in float32 (largest difference $7.9 \times 10^{-6}$, bound $10^{-4}$; the three uses that differed lay within $10^{-4}$ of the 0.01 threshold) and, for each new model on one prose and one code document cut to 4{,}096 tokens (6{,}144 for Mistral-7B, beyond its window), with the architecture's own eager attention in float32 (largest difference $4.8 \times 10^{-7}$, no use differing); that they reproduce the output of the model's attention kernel (relative error at most 0.0019, bound 0.02); that the capture leaves the forward pass unchanged; that each captured layer receives the configured mask; and that the GPU memory stays within 36{,}864~MiB.
In that smoke the sampled GPU memory peaked at 35{,}333~MiB, within the 36{,}864~MiB limit, but PyTorch's peak reserved memory for Ministral-3-8B at 32{,}768 tokens was 39{,}812~MiB, above it.
Before any Ministral-3-8B measurement we therefore cancelled its run, which had not started, and registered a change that left the measurement unchanged: a second smoke and the single Ministral-3-8B run used PyTorch's expandable memory segments, and the second smoke's memory gate also counted PyTorch's reserved memory.
The second smoke reproduced the first smoke's check values and its count of 11{,}709{,}430 uses on the 32{,}768-token timing document.
With expandable segments, the peak of the second smoke and of the run, by either measure, was at most 23{,}121~MiB.

\paragraph{A model trained to certify its far reads.}
The model had 12 layers of width 768: 9 local layers attend with rotary positions to the query's block of 128 tokens and the two blocks before it, and 3 far layers attend without positions to the same blocks and to the 4 far blocks per query block with the largest box bound; this interleaving of layers without positions and windowed layers with rotary positions is SWAN-GPT's \citep{puvvada2025swan}.
It was trained from scratch on FineWeb-Edu with T's recipe, but on 4{,}096-token sequences and 77\% of T's tokens, with the next-token loss plus 0.05 times the mean certificate of its unread far blocks.
When certifying, a far layer reads far blocks in decreasing order of their box bound until the certificate is at most 0.1; the fractions read count far blocks over queries with at least 16 far blocks, at 4{,}096, 16{,}384 and 65{,}536 tokens.

\paragraph{Dynamic evaluation (Section~\ref{sec:limits}).}
We used dynamic evaluation \citep{krause2018dynamic}: the model reads each document in eight chunks of 256 tokens, sees each chunk without the earlier ones, and takes one optimizer step after each chunk, with its weights reset for every document.
The gain is the drop in per-token loss against the frozen model on every chunk after the first.
The forgetting is $\mathrm{KL}(p_0 \,\|\, p_1)$ between the frozen and the adapted model's next-token distributions on held-out FineWeb-Edu text \citep{penedo2024fineweb}.
For the 12B model, whose Adam moments do not fit on one 80\,GB GPU, we initially took Adam's first step at every step, that is, sign descent \citep{bernstein2018signsgd}.
On 48 test documents its slope between learning rates $3\times10^{-7}$ and $10^{-6}$ was 2.33, and the same optimizer gave 2.24 at 1B on the documents of the Adam run.
That 12B slope met our registered rule, a slope of at least 1.6, and missed our registered point prediction of 2.7, though it lies inside the registered 80\% interval $[2.0, 3.5]$.
We then sharded the weights, gradients and Adam moments over four GPUs \citep{zhao2023fsdp}, keeping the 27B model's moments in host memory between steps \citep{ren2021zerooffload}, and ran Adam itself.

\paragraph{Keeping updates by a test, at 12B.}
The confirmatory screen ran the design of the second screen on Gemma-3-12B, test seeds 30, 31 and 32, and on Ministral-3-14B-Base, seeds 30 and 31, with each backbone in bfloat16 and its output head in float32, so that the tags' closed forms stay exact given the hidden states.
RANDOM and LEDGER wrote exactly TC's number of tags in the same run, and there was no LoRA arm.

\paragraph{A second model.}
Ministral-3-8B-Base ran at $N = 32{,}768$ tokens in the full condition and with windows $W \in \{1{,}024, 4{,}096, 16{,}384\}$, in which every layer sees the first token and the last $W$ positions; every condition used an explicit boolean mask, so all ran the same kernel.
Prose documents are the first 128 FineWeb-Edu training documents with at least 32{,}767 tokens in Ministral's tokenizer and at least 30{,}000 in Gemma's; code documents are the first 64 Python package units with at least 32{,}767 tokens, taken in turn from the installed packages in alphabetical order.
Each scored sequence is a beginning-of-sequence token followed by the document's first 32{,}767 tokens, 32{,}768 in all.
The pipeline is that of Section~\ref{sec:share}: calibration on even documents and test on odd ones, orders 2, 4, 8, 16 and 32, one mixture weight per cell.

\begin{table}[ht]
\caption{State bits after a context of $N$ tokens, measured from the cache each model returned (G: $10^9$ bits).}
\label{tab:state}
\centering
\footnotesize
\begin{tabular}{lcccc}
\toprule
model & 1K & 4K & 16K & 64K \\
\midrule
Ministral-3-8B & 1.14 G & 4.56 G & 18.3 G & 73.0 G \\
gemma-3-4b & 1.14 G & 1.64 G & 3.66 G & 11.7 G \\
gemma-3-12b & n/t & n/t & n/t & 37.0 G \\
Mistral-7B & 1.07 G & 4.29 G & 4.29 G & 4.29 G \\
Nemotron-3.5 & 0.45 G & 0.60 G & 1.20 G & n/t \\
Mamba-Codestral & 2.19 G & 2.19 G & 2.19 G & 2.19 G \\
\bottomrule
\end{tabular}
\end{table}

\section{Extended related work}
\label{app:related}

This appendix gives the background of our question; Supplement~\ref{supp:related} extends each paragraph of Section~\ref{sec:related} with further work.

A Transformer decoder keeps a key and a value vector for every token it has read, in every attention layer \citep{vaswani2017attention}.
Its memory grows with the context, and every new token attends to all earlier ones.
They pay in recall.
Models with a fixed-size state copy and retrieve from their context worse than Transformers \citep{jelassi2024repeat,wen2024rnns}; in one comparison, recall of information mentioned earlier in the context explains 82\% of the perplexity gap between gated convolutions and attention \citep{arora2023zoology}; and a model's state size trades off against its recall \citep{arora2024based,arora2024jrt}.
Hybrid models therefore keep attention beside the recurrent state, in interleaved layers \citep{lieber2024jamba,ren2025samba}, in parallel heads \citep{dong2025hymba}, in one attention block with a compressive memory \citep{munkhdalai2024infini}, or as a bounded exact cache \citep{cui2026hola}.

A pointer to that position costs about $\log_2 N$ bits for $N$ tokens; the far key-value cache of Gemma-3-1B costs 32{,}768 bits per token (Section~\ref{sec:index}).
Compressors have long exploited earlier occurrences of the current context: LZ77 \citep{ziv1977universal} and the compressors based on it replace factors of the text with a reference to a previous occurrence \citep{crochemore2012rightmost}, PPM predicts with high-order context models through partial string matching \citep{cleary1984ppm}, also with contexts of unbounded length \citep{cleary1995unbounded}, and the match model of context-mixing compressors predicts the symbol that followed and mixes that prediction with others \citep{mahoney2007lpaq1}; see also the LZP compressor \citep{bloom1996lzp}.
A cache brought copying from the context into language models for speech recognition \citep{kuhn1990cache}, and continuous cache and pointer models brought it into neural language models \citep{grave2017cache,merity2017pointer}.
In Transformers, induction heads complete a token sequence $A\,B \dots A$ with $B$ \citep{olsson2022induction}; RWKV-8's ROSA feeds the network the token that followed the longest earlier occurrence of the current suffix \citep{blinkdl2025rosa,thorballer2026rosaeval}; and speculative decoders draft tokens by the same lookup \citep{yang2023llma,hu2024samdecoding}.
The open question is how much of a pretrained Transformer's gain from distant context is this kind of recall.
\citet{sun2021longrange} found that context beyond 2K tokens improved the predictions of two long-range models only on a small set of tokens, such as tokens that can be copied from far back in the text, and \citet{fang2024perplexity} found that perplexity averages away the few tokens that need long context.
Induction heads may be the mechanism of most in-context learning, the fall in loss at later token positions, in large Transformers \citep{olsson2022induction}.
With training, exact suffix retrieval restores much of the long-context ability of a pretrained model with windowed attention \citep{zheng2026rosatuning}; without changing the model, an exact-retrieval side channel with a trained read, added to a frozen 0.5B model with a 512-token window, was inert on ordinary prose and helped on verbatim repeats beyond the window \citep{thorballer2026rosaeval}.
For frozen pretrained models, we found no measurement of the share of the far-context gain (the loss that full attention saves over a window) that an exact memory with constant work per token recovers, nor of how that share falls when the memory is bounded.
Lower bounds on the state that recall needs are stated for particular tasks and model classes, in asymptotic or averaged form \citep{bhattamishra2024separations,sanford2023representational,arora2024jrt,wang2026compression,haris2025compression}, and a mutual-information scaling law of natural text bounds how fast a model's history state must grow for long-context modelling \citep{chen2025l2m}.
Memory summed over lags has long been studied for linear networks: the short-term memory of echo state networks \citep{jaeger2002short}, the temporal memory capacity of linear recurrent networks, which scales with their size \citep{white2004short}, and the Fisher memory of any network of $N$ neurons, which summed over lags is at most $N$ \citep{ganguli2008memory}; see also the information processing capacity of dynamical systems \citep{dambre2012information}.
Later bounds cover reservoirs \citep{ballarin2024memory,gonon2020memory}, linear recurrent memories with Gaussian noise \citep{lee2026fisher} and complex synapses \citep{lahiri2013frontier}.
In the records we could check, we found none of the form we prove for an arbitrary memory, with recall counted against its number of states, and none that is machine-checked.

\end{document}